\documentclass[11pt,a4paper]{article}

\usepackage[left=17mm,right=17mm,top=22mm,bottom=22mm]{geometry}
\usepackage[T1]{fontenc}
\usepackage[english]{babel}
\usepackage{amsmath,amssymb}
\usepackage{newtxtext,newtxmath}
\usepackage{bm}
\usepackage{graphicx}
\usepackage{multirow}
\usepackage{array}
\usepackage{caption}
\usepackage[section]{placeins}

\usepackage[backend=biber,style=apa]{biblatex}
\renewcommand{\topfraction}{0.9}

\renewcommand{\textfraction}{0.07}

\usepackage[hidelinks]{hyperref}
\title{Relative-PPP: Drift-Suppressed Trajectory Estimation Using Error-Compensated Ionosphere-Free Time-Differenced Carrier Phase}

\author{Daiki Niimi\textsuperscript{1,*} \qquad Taro Suzuki\textsuperscript{2} \qquad Junichi Meguro\textsuperscript{3} \qquad Yoshiharu Amano\textsuperscript{1}}
\date{}

\begin{document}
\maketitle

\begin{center}
\small
\begin{minipage}{0.96\textwidth}
\centering
\textsuperscript{1}Department of Applied Mechanics and Aerospace Engineering, Graduate School of Fundamental Science and Engineering, Waseda University, Tokyo, Japan\par
\textsuperscript{2}Department of Advanced Robotics, Faculty of Advanced Engineering, Chiba Institute of Technology, Chiba, Japan\par
\textsuperscript{3}Department of Mechatronics Engineering, Faculty of Science and Technology, Meijo University, Aichi, Japan\par
\vspace{0.6em}

*Daiki Niimi, Department of Applied Mechanics and Aerospace Engineering, Waseda University, 17 Kikui-cho, Shinjuku-ku, Tokyo 162-0044, Japan.\par
\href{mailto:daiki.niimi@ruri.waseda.jp}{daiki.niimi@ruri.waseda.jp}
\end{minipage}
\end{center}

\begin{center}
\small\itshape
Submitted to NAVIGATION, Journal of the Institute of Navigation. See \href{https://navi.ion.org}{navi.ion.org}
\end{center}

\begin{abstract}
This paper proposes Relative-PPP, a real-time trajectory estimation method using time-differenced carrier phase (TDCP) measurements from a single global navigation satellite system (GNSS) receiver. Precise point positioning (PPP) requires a long convergence period for centimeter-level absolute positioning, whereas TDCP provides precise relative displacements without initial convergence. However, accumulating TDCP-derived displacements leads to drift over time, while cycle slips can significantly degrade trajectory estimation accuracy. Relative-PPP compensates for ionospheric and tropospheric delays and satellite orbit and clock errors using error-compensated ionosphere-free TDCP (EC-IF-TDCP), enabling accurate long-interval constraints in factor graph optimization to suppress drift. Furthermore, a two-dimensional factor combining EC-IF-TDCP and geometry-free TDCP enables frequency-specific cumulative cycle slip estimation without discarding affected observations. Evaluation using five publicly available unmanned aerial vehicle (UAV) flight datasets lasting approximately 20--30 min each demonstrates maximum 3D relative position errors below 0.18 m.
\end{abstract}


\section{Introduction}

Global navigation satellite systems (GNSS) are widely used to estimate the position of outdoor mobile robots, including unmanned aerial vehicles (UAVs). In particular, real-time kinematic (RTK) GNSS is used for high-accuracy positioning using observations from a reference station with known coordinates. However, RTK-GNSS requires real-time observations from a nearby reference station, typically within 10--20 km of the rover. As the baseline length increases, common errors become less correlated between the two receivers, leading to reduced positioning accuracy \parencite{gnss_general}.

In contrast, precise point positioning (PPP) enables high-accuracy absolute positioning using a single GNSS receiver \parencite{ppp1,ppp2}. It uses precise satellite orbit and clock products to correct satellite-related errors and ionosphere-free (IF) combinations of dual-frequency observations to eliminate first-order ionospheric delay. The receiver position, receiver clock bias, zenith total delay (ZTD), and float carrier phase ambiguities are then estimated jointly, allowing PPP to achieve centimeter-level positioning accuracy. However, PPP needs an initial convergence time of several tens of minutes before it provides an accurate solution \parencite{ppp_converge}. This long convergence time limits its applicability to navigation applications that require rapid initialization, such as autonomous vehicles and UAVs.

However, not all navigation applications require absolute positioning. For applications operating in a local coordinate frame, accurate trajectory estimation relative to a reference point can be sufficient. For example, a UAV performing a local mission can navigate and return to its takeoff point using its trajectory relative to the initial position, without knowing the absolute coordinates of that point. To estimate such relative trajectories, several methods use time-differenced carrier phase (TDCP) measurements from a single GNSS receiver \parencite{tr-rtk,gnss_odometry}. TDCP is obtained by differencing carrier phase measurements between two epochs. When the time interval is short, changes in satellite orbit and clock errors and in ionospheric and tropospheric delays are small. Moreover, the integer ambiguity cancels out as long as no cycle slip occurs \parencite{tdcp_general1,tdcp_general2}. These properties allow TDCP to provide precise constraints on relative receiver motion without requiring a convergence period. However, estimating a trajectory by accumulating these displacements introduces drift as residual errors build up over time.

\begin{figure}[t]
  \centering
  \includegraphics[width=\textwidth]{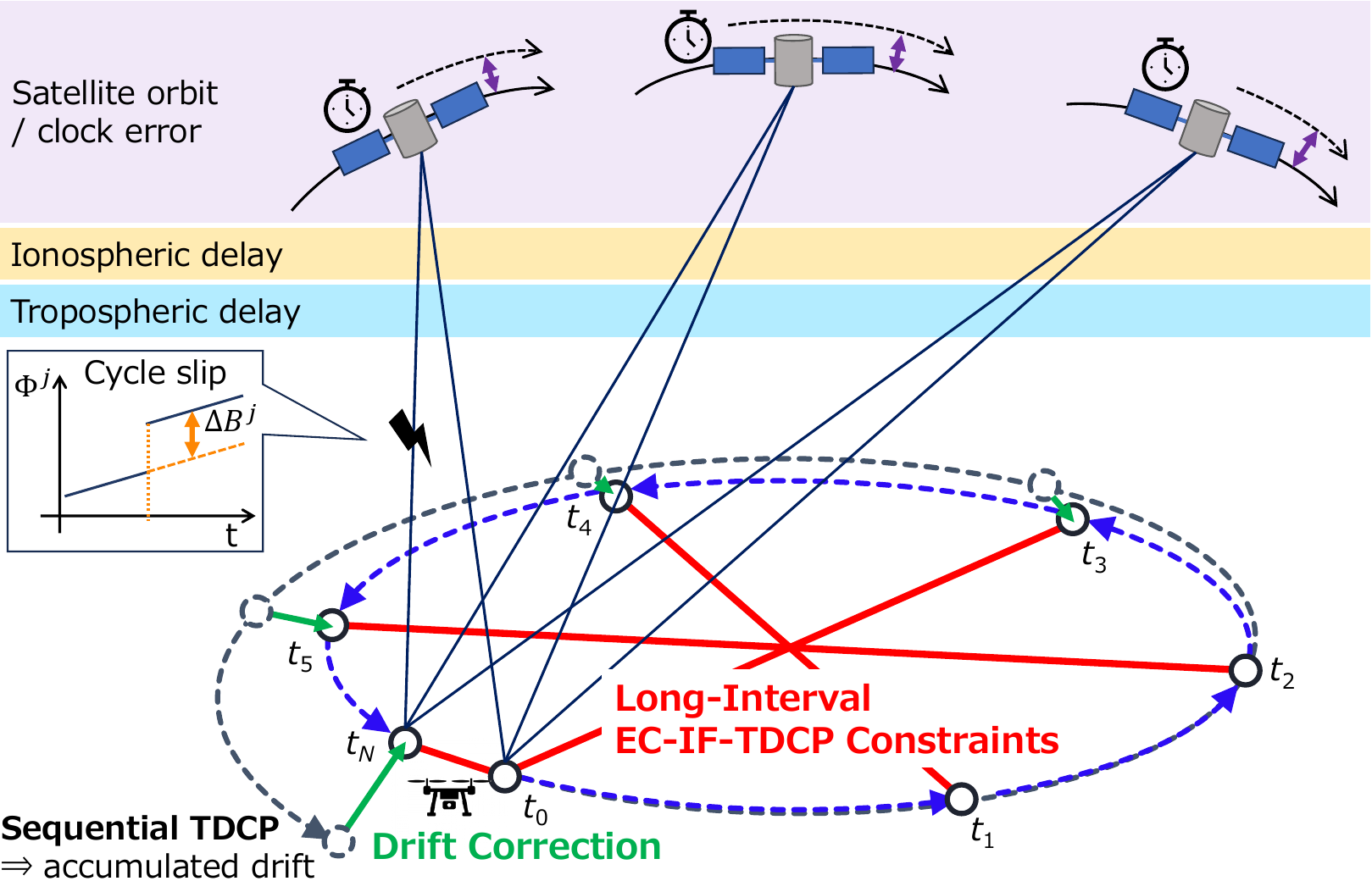}
  \caption{Overview of the proposed Relative-PPP. Trajectory estimation based on sequential TDCP accumulates drift over time. In Relative-PPP, EC-IF-TDCP is constructed by compensating for satellite orbit and clock errors, ionospheric and tropospheric delays, and cycle slips. This provides accurate constraints between temporally distant states, allowing Relative-PPP to achieve drift-suppressed trajectory estimation.}
  \label{overview}
\end{figure}

Therefore, this paper proposes Relative-PPP, a real-time trajectory estimation method using TDCP measurements from a single GNSS receiver. Figure~\ref{overview} shows an overview of the proposed method. In addition to TDCP constraints between consecutive epochs, Relative-PPP introduces constraints between epochs separated by long time intervals into factor graph optimization (FGO). These additional constraints suppress accumulated drift by accurately constraining relative displacements between temporally distant epochs. However, long-interval TDCP is affected by changes in satellite orbit and clock errors, ionospheric and tropospheric delays, and cycle slips. To address these problems, error-compensated ionosphere-free TDCP (EC-IF-TDCP) is introduced. EC-IF-TDCP accounts for satellite orbit and clock errors using corrections from the Multi-GNSS Advanced Orbit and Clock Augmentation (MADOCA) PPP service \parencite{madoca,madoca_ppp_ito2026} and eliminates first-order ionospheric delay through the IF linear combination. The tropospheric delay is also estimated as a state variable in the optimization. Furthermore, EC-IF-TDCP is combined with geometry-free (GF) TDCP in a two-dimensional factor to estimate cumulative cycle slips separately for each satellite and frequency without rejecting affected observations. Together, these techniques enable accurate relative displacement constraints between epochs widely separated in time. This allows Relative-PPP to suppress drift and achieve centimeter-level trajectory estimation, even in environments where cycle slips occur frequently, without requiring a convergence period or terrestrial communication infrastructure.

\section{Related Work and Contributions}

\subsection{PPP}

PPP was originally developed to achieve high-accuracy positioning using a single GNSS receiver \parencite{ppp1,ppp2}. Early PPP methods were mainly intended for post-processing because precise satellite orbit and clock products were not readily available in real time. Conventional dual-frequency PPP uses IF combinations of pseudorange and carrier phase measurements to eliminate first-order ionospheric delay. The receiver position, receiver clock bias, ZTD, and float carrier phase ambiguities are then estimated jointly.

With the development of GNSS monitoring networks and communication infrastructure, precise satellite orbit and clock corrections have become available in real time. The International GNSS Service (IGS) Real-Time Service (RTS) provides precise corrections globally through internet-based data streams \parencite{igs_rts}. Satellite-based correction services, such as the Galileo High Accuracy Service (HAS), BeiDou PPP-B2b, and Quasi-Zenith Satellite System (QZSS) MADOCA-PPP, have also been established \parencite{galileo_has,galileo_has_fernandez2022,beidou_pppb2b,madoca,madoca_ppp_ito2026}. Galileo HAS provides global coverage, whereas BeiDou PPP-B2b and MADOCA-PPP primarily serve China and its surrounding regions and the Asia-Oceania region, respectively. These satellite-based services eliminate the need for terrestrial communication links at the receiver but require compatible receivers and are subject to service coverage limitations. These developments have enabled real-time PPP using a single GNSS receiver. However, PPP typically requires several tens of minutes to converge to an accurate solution \parencite{ppp_converge}. Although regional augmentation services such as the QZSS Centimeter Level Augmentation Service (CLAS) enable faster convergence, they rely on corrections derived from regional reference station networks \parencite{clas}. Thus, achieving rapid high-accuracy absolute positioning without relying on regional reference station infrastructure remains challenging.

\subsection{Relative Positioning and Trajectory Estimation}
Several approaches have been developed to estimate relative displacements and trajectories without requiring accurate absolute positioning. One approach is temporal point positioning (TPP), which uses carrier phase measurements and precise satellite orbit and clock products to estimate displacements relative to a reference epoch \parencite{tpp_li2013}. An improved method first estimates the current position and float ambiguities using PPP, then uses these ambiguities to estimate the reference-epoch position \parencite{time_relative_lu2021}. The relative displacement is obtained from the difference between the two estimated positions.

Alternatively, relative trajectories can be estimated by integrating velocities obtained from GNSS Doppler measurements \parencite{doppler_vel} or relative displacements obtained from TDCP measurements. TDCP can provide more accurate velocity estimates than Doppler measurements, achieving millimeter-per-second accuracy under favorable conditions \parencite{tdcp_general2}. Its effectiveness has also been demonstrated in urban environments and smartphone GNSS positioning \parencite{tdcp_urban,tdcp_smartphone1,tdcp_smartphone2}. However, when a trajectory is estimated by accumulating TDCP-derived relative displacements, residual errors also accumulate, leading to drift over time. To suppress this drift, time-relative RTK-GNSS (TR-RTK-GNSS) introduces relative displacement constraints between non-consecutive epochs into pose graph optimization of a Doppler-derived trajectory \parencite{tr-rtk}. These constraints are obtained from carrier phase measurements differenced across epochs and satellites using a single GNSS receiver. However, TR-RTK-GNSS requires successful integer ambiguity resolution, which can be difficult when cycle slips occur frequently.

To address this limitation, GNSS Odometry directly incorporates TDCP measurements into FGO and estimates cumulative cycle slips as state variables \parencite{gnss_odometry}. In addition to constraints between consecutive epochs, it introduces TDCP constraints between non-consecutive epochs to suppress drift without requiring integer ambiguity resolution. The method accounts for satellite orbit and clock errors using broadcast ephemerides and mitigates ionospheric and tropospheric delays using empirical models \parencite{klobuchar,saastamoinen}. However, residual errors become more significant as the time difference between constrained epochs increases. Therefore, the original implementation limits the time difference of these additional constraints to 60 s, restricting the use of constraints over longer time intervals. Furthermore, GNSS Odometry optimizes the entire trajectory in batch and does not demonstrate real-time trajectory estimation.

\subsection{Contributions of This Paper}

The main contributions of this paper are as follows.

\begin{itemize}
    \item Relative-PPP enables high-accuracy, real-time trajectory estimation using a single GNSS receiver without requiring a nearby reference station.
    \item The proposed EC-IF-TDCP enables accurate displacement constraints over time intervals well beyond the 60 s limit imposed in conventional GNSS Odometry, allowing Relative-PPP to suppress accumulated drift while retaining the same reference states over extended periods.
    \item A two-dimensional factor combining EC-IF-TDCP and GF-TDCP enables the explicit estimation of cumulative cycle slips for each satellite and frequency, allowing long-interval constraints to be maintained without discarding affected observations.
    \item Evaluation using five publicly available UAV flight datasets, each lasting approximately 20--30 min, demonstrates that Relative-PPP achieves high-accuracy trajectory estimation while suppressing accumulated drift.
\end{itemize}

\section{Proposed Method}

In this paper, we propose Relative-PPP, which extends conventional GNSS Odometry \parencite{gnss_odometry} to enable real-time trajectory estimation. Relative-PPP uses EC-IF-TDCP to accurately constrain relative displacements between epochs separated by long time intervals, effectively suppressing accumulated drift.

\subsection{EC-IF-TDCP}
\subsubsection{TDCP Observation Model}
The carrier phase measurement $\Phi_t^k$ from satellite $k$ at time $t$ is modeled as

\begin{equation}
    \lambda \Phi_t^{k}
    =
    r_t^{k}
    + \lambda B_t^{k}
    + c(\delta t_t-\delta T^{k}_t)
    + D^k_t
    - I_t^{k}
    + T_t^{k}
    + \epsilon_{\Phi,t}^k
    \label{carrier_model}
\end{equation}

where $\lambda$ is the carrier wavelength, $r_t^k$ is the geometric range, and $B_t^k$ is the carrier phase ambiguity. The terms $c$, $\delta t_t$, and $\delta T_t^k$ denote the speed of light, receiver clock bias, and satellite clock bias, respectively. The remaining terms $D_t^k$, $I_t^k$, $T_t^k$, and $\epsilon_{\Phi,t}^k$ represent the satellite orbit error, ionospheric delay, tropospheric delay, and measurement noise, respectively. The TDCP observation between epochs $t_1$ and $t_2$ is then obtained by differencing Equation~\eqref{carrier_model} at the two epochs.

\begin{align}
    \lambda \Delta\Phi^{k}_{t_2,t_1}
    &= \lambda \left[\Phi^{k}_{t_2}-\Phi^{k}_{t_1}\right]
    \nonumber\\
    &=
    \Delta r^{k}_{t_2,t_1}
    + \lambda\left(B^{k}_{t_2}-B^{k}_{t_1}\right)
    + c\Delta\delta t_{t_2,t_1}
    - c\Delta\delta T^{k}_{t_2,t_1}
    + \Delta D^{k}_{t_2,t_1}
    - \Delta I^{k}_{t_2,t_1}
    + \Delta T^{k}_{t_2,t_1}
    + \Delta\epsilon^k_{\Delta\Phi}
    \label{tdcp_model}
\end{align}

Here, $\Delta(\cdot)_{t_2,t_1}$ denotes the change in each term from $t_1$ to $t_2$. Typically, TDCP uses carrier phase measurements from consecutive epochs separated by short time intervals, often 1 s or less. Over such intervals, changes in satellite orbit and clock errors and in ionospheric and tropospheric delays are generally small. Furthermore, the carrier phase ambiguity cancels out in the time difference as long as no cycle slip occurs. Therefore, TDCP provides accurate constraints on changes in geometric range while accounting for changes in the receiver clock bias \parencite{tdcp_general1,tdcp_general2}.

In contrast, the proposed method introduces TDCP constraints between non-consecutive epochs without imposing a predefined upper limit on their time separation. As the time interval increases, changes in satellite orbit and clock errors and in ionospheric and tropospheric delays become increasingly significant. Moreover, longer intervals increase the likelihood of cycle slips, with a single-cycle slip introducing an error of approximately 0.2 m at the GPS L1 frequency. These errors can significantly degrade the accuracy of relative displacement constraints. To address these problems, the proposed EC-IF-TDCP accounts for satellite orbit and clock errors and eliminates first-order ionospheric delay using the IF linear combination. In addition, tropospheric delay and cumulative cycle slips at each frequency are explicitly estimated as state variables. The following sections describe how these errors are accounted for.

\subsubsection{Ionospheric Delay}
The ionospheric delay is commonly estimated using empirical models such as the Klobuchar model \parencite{klobuchar}. However, residual errors remain after applying these models and can affect TDCP measurements between epochs separated by long time intervals. The first-order ionospheric delay is inversely proportional to the square of the carrier frequency. Its effect can therefore be eliminated using an IF linear combination of dual-frequency TDCP measurements \parencite{gnss_general}.

In this study, the IF combination is formed using L1 and L2 measurements. The combination coefficients are defined as $\alpha_1=f_1^2/(f_1^2-f_2^2)$ and $\alpha_2=-f_2^2/(f_1^2-f_2^2)$, where $f_1$ and $f_2$ are the L1 and L2 carrier frequencies, respectively. The resulting IF-TDCP between epochs $t_1$ and $t_2$ is expressed as

\begin{equation}
\begin{aligned}
    \alpha_1\lambda_1\Delta\Phi_{t_2,t_1,1}^{k}
    + \alpha_2\lambda_2\Delta\Phi_{t_2,t_1,2}^{k}
    & =
    \Delta r_{t_2,t_1}^{k}
    + \alpha_1\lambda_1
    \left(B_{t_2,1}^{k}-B_{t_1,1}^{k}\right)
    + \alpha_2\lambda_2
    \left(B_{t_2,2}^{k}-B_{t_1,2}^{k}\right) \\
    &\quad
    + c\Delta\delta t_{t_2,t_1}
    - c\Delta\delta T_{t_2,t_1}^{k}
    + \Delta D_{t_2,t_1}^{k}
    + \Delta T_{t_2,t_1}^{k}
    + \Delta\epsilon_{\Delta \mathrm{IF}}^{k}
\end{aligned}
\label{if_tdcp}
\end{equation}

where $\lambda_1$ and $\lambda_2$ are the carrier wavelengths corresponding to frequencies $f_1$ and $f_2$, respectively.

\subsubsection{Satellite Orbit and Clock Errors}

Satellite orbit and clock errors remain when broadcast ephemerides are used. Their temporal variations and possible discontinuities at ephemeris updates can affect TDCP between epochs separated by long time intervals \parencite{broadcast_discontinuity}. To mitigate these effects, Relative-PPP uses precise satellite orbit and clock corrections from MADOCA-PPP \parencite{madoca,madoca_ppp_ito2026}. These corrections are delivered via QZSS satellite signals in the Asia-Oceania region without requiring terrestrial communication links. They reduce the effects of $\Delta D_{t_2,t_1}^{k}$ and $\Delta\delta T_{t_2,t_1}^{k}$ in Equation~\eqref{if_tdcp}.

\subsubsection{Tropospheric Delay}

Tropospheric delay is commonly estimated using empirical models such as the Saastamoinen model \parencite{saastamoinen}. However, residual errors remain because atmospheric conditions vary spatially and temporally, particularly the water vapor content. These errors can become significant for low-elevation satellites, where zenith delay errors are amplified along the slant path \parencite{niel,rocken2001}. To mitigate these effects, Relative-PPP computes the zenith hydrostatic delay (ZHD) using the Saastamoinen model and estimates the zenith wet delay (ZWD) as a state variable. The tropospheric delay $T_t^k$ in the direction of satellite $k$ at time $t$ is expressed as

\begin{equation}
T_t^k
=
m_{\mathrm{H}}(el_t^k) Z_{\mathrm{H},t}
+
m_{\mathrm{W}}(el_t^k) Z_{\mathrm{W},t}
\label{tropo_model}
\end{equation}

where $Z_{\mathrm{H},t}$ and $Z_{\mathrm{W},t}$ are the ZHD and ZWD, respectively. The terms $m_{\mathrm{H}}(el_t^k)$ and $m_{\mathrm{W}}(el_t^k)$ are the corresponding Niell mapping functions, with $el_t^k$ denoting the satellite elevation angle \parencite{niel}.

\subsubsection{Cycle Slip Detection}
Cycle slips are detected using two commonly used methods \parencite{cycleslip_detect}. The first uses the loss-of-lock indicator (LLI) provided by GNSS receivers. The second uses the time-differenced GF combination of dual-frequency carrier phase measurements, expressed as

\begin{align}
    \lambda_1\Delta\Phi_{t_2,t_1,1}^{k}
    -
    \lambda_2\Delta\Phi_{t_2,t_1,2}^{k}
    & =
    \lambda_1
    \left(
    B_{t_2,1}^{k}-B_{t_1,1}^{k}
    \right)
    -
    \lambda_2
    \left(
    B_{t_2,2}^{k}-B_{t_1,2}^{k}
    \right)
    -
    \Delta I_{t_2,t_1,1}^{k}
    +
    \Delta I_{t_2,t_1,2}^{k}
    +
    \Delta\epsilon_{\Delta\mathrm{GF}}^{k}
    \label{gf_tdcp}
\end{align}

The GF combination eliminates geometric range and other frequency-independent terms, while retaining changes in carrier phase ambiguities and ionospheric delays. To reduce the effects of ionospheric variations, the ionospheric delay in GF-TDCP is corrected using the Klobuchar model \parencite{klobuchar}. Therefore, a cycle slip is detected when the absolute value of the corrected GF-TDCP between consecutive epochs exceeds a threshold, which is set to 0.05 m in this study, as the corrected GF-TDCP is generally close to zero in the absence of cycle slips. However, GF-TDCP alone cannot determine the cumulative cycle slips at each frequency. To address this limitation, Relative-PPP combines EC-IF-TDCP and GF-TDCP in a two-dimensional factor to estimate cumulative cycle slips at each frequency within FGO, as described in the following section.

\subsection{Factor Graph Structure}

\begin{figure}[tbp]
    \centering
    \includegraphics[width=\textwidth]{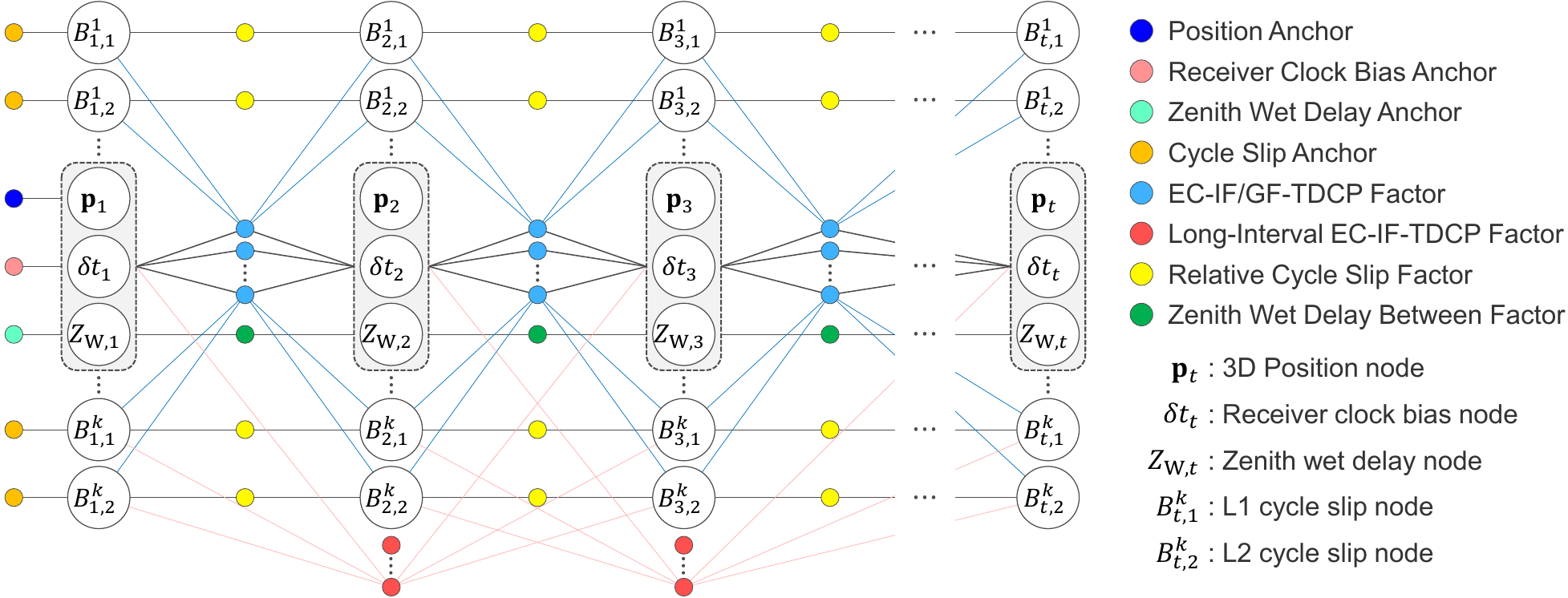}
    \caption{Factor graph structure of Relative-PPP.}
    \label{graph}
\end{figure}

Figure~\ref{graph} illustrates the factor graph structure of Relative-PPP. The state variables consist of the 3D receiver position $\mathbf{p}_t$, receiver clock bias $\delta t_t$, and ZWD $Z_{\mathrm{W},t}$. In addition, cumulative cycle slips are maintained as separate state variables $B^k_{t,1}$ and $B^k_{t,2}$ for each satellite at the L1 and L2 frequencies, respectively. A key feature of this graph is that it uses only TDCP-based GNSS measurement factors, including constraints between consecutive and non-consecutive epochs. Since these factors constrain changes between epochs rather than absolute values, Relative-PPP applies prior constraints to the initial states $\mathbf{p}_0$, $\delta t_0$, $Z_{\mathrm{W},0}$, $B^k_{0,1}$, and $B^k_{0,2}$. The subsequent states are then estimated relative to these initial states. 

\subsubsection{EC-IF/GF-TDCP Factor}

The two-dimensional TDCP factor combines EC-IF-TDCP and GF-TDCP measurements to jointly constrain receiver displacement, receiver clock bias, ZWD, and cumulative cycle slips at the L1 and L2 frequencies. The corresponding residual vector $\mathbf{e}^k_{\mathrm{ECIFGF},t_2,t_1}=[e^k_{\mathrm{ECIF},t_2,t_1},e^k_{\mathrm{GF},t_2,t_1}]^\top$ is defined as

\begin{align}
    e^k_{\mathrm{ECIF},t_2,t_1}
    &=
    \alpha_1\lambda_1\Delta\Phi_{t_2,t_1,1}^{k}
    + \alpha_2\lambda_2\Delta\Phi_{t_2,t_1,2}^{k}
    - \Delta L_{t_2,t_1}^{k}
    \nonumber\\
    &\quad
    -\Bigl\{
    -\mathbf{u}_{t_2}^{k}\cdot\Delta\mathbf{p}_{t_2,t_1}
    + c\Delta\delta t_{t_2,t_1}
    + \Delta T_{t_2,t_1}^{k}
    + \alpha_1\lambda_1\Delta B^k_{t_2,t_1,1}
    + \alpha_2\lambda_2\Delta B^k_{t_2,t_1,2}
    \Bigr\}
    \label{e_if}\\
    e^k_{\mathrm{GF},t_2,t_1}
    &=
    \lambda_1\Delta\Phi_{t_2,t_1,1}^{k}
    - \lambda_2\Delta\Phi_{t_2,t_1,2}^{k}
    -\Bigl\{
    \lambda_1\Delta B^k_{t_2,t_1,1}
    - \lambda_2\Delta B^k_{t_2,t_1,2}
    \Bigr\}
    +
    \Delta I_{t_2,t_1,1}^{k}
    -
    \Delta I_{t_2,t_1,2}^{k}
    \label{e_gf}
\end{align}

where $\Delta B^k_{t_2,t_1,i}=B^k_{t_2,i}-B^k_{t_1,i}$ $(i=1,2)$ represents the change in the cumulative cycle slip at each frequency. In Equation~\eqref{e_if}, the geometric range change $\Delta r_{t_2,t_1}^k$ in Equation~\eqref{if_tdcp} is approximated by two components. The first, $\Delta L_{t_2,t_1}^k$, represents the range change due to satellite motion, while the second, $-\mathbf{u}_{t_2}^{k}\cdot\Delta\mathbf{p}_{t_2,t_1}$, represents the range change due to receiver motion. Here, $\mathbf{u}_{t_2}^{k}$ is the line-of-sight unit vector to satellite $k$ at epoch $t_2$. In this formulation, MADOCA-PPP corrections are applied to the satellite orbit and clock, while the tropospheric delay change $\Delta T_{t_2,t_1}^{k}$ is computed using Equation~\eqref{tropo_model}. In Equation~\eqref{e_gf}, $\Delta{I}_{t_2,t_1,i}^{k}$ represents the change in the ionospheric delay estimated using the Klobuchar model at each frequency.

EC-IF-TDCP and GF-TDCP contain the same L1 and L2 cycle slip changes but provide two linearly independent combinations of these unknowns. By jointly incorporating these two observation equations into FGO, the cumulative cycle slips at each frequency can be estimated separately. The resulting two-dimensional factor contributes the following weighted squared residual to the optimization objective.

\begin{equation}
    \left\|\mathbf{e}^k_{\mathrm{ECIFGF},t_2,t_1}\right\|^2_{\boldsymbol{\Omega}^k_{\mathrm{ECIFGF}}}
    =
    \mathbf{e}^{k\top}_{\mathrm{ECIFGF},t_2,t_1}\,
    \boldsymbol{\Omega}^k_{\mathrm{ECIFGF}}\,
    \mathbf{e}^k_{\mathrm{ECIFGF},t_2,t_1}
    \label{cost_ifgf}
\end{equation}

where $\boldsymbol{\Omega}^k_{\mathrm{ECIFGF}}$ is the information matrix, defined as the inverse of the covariance matrix of the EC-IF-TDCP and GF-TDCP measurements. The covariance matrix is empirically modeled as a function of the satellite elevation angles at both epochs.

\subsubsection{Long-Interval EC-IF-TDCP Factor}

The long-interval EC-IF-TDCP factor directly connects non-consecutive states to suppress drift accumulated through EC-IF/GF-TDCP factors connecting consecutive states. Its residual is defined by Equation~\eqref{e_if}, and the corresponding cost function is expressed as

\begin{equation}
    \left\|e^k_{\mathrm{ECIF},t_2,t_1}\right\|^2_{\Omega^k_{\mathrm{ECIF}}}
    =
    e^k_{\mathrm{ECIF},t_2,t_1}\,
    \Omega^k_{\mathrm{ECIF}}\,
    e^k_{\mathrm{ECIF},t_2,t_1}
    \label{cost_longif}
\end{equation}

where $\Omega^k_{\mathrm{ECIF}}$ is the information weight of the EC-IF-TDCP residual, defined as the inverse of its variance. As with the EC-IF/GF-TDCP factor, the variance is empirically modeled according to the satellite elevation angles at both epochs. However, the uncertainty associated with residual correction errors generally increases with the time interval between epochs. Therefore, the standard deviation is modeled to gradually increase with the time interval $t_2-t_1$ and approach a constant value.

While the above variance model accounts for the uncertainty of individual TDCP measurements, consecutive and long-interval TDCP measurements are statistically correlated because they are derived from the same carrier phase observations. Relative-PPP neglects these correlations in FGO and treats each factor as an independent contribution to the objective function. With consecutive TDCP factors alone, small errors in displacement estimates can accumulate into substantial trajectory drift despite small individual residuals. In contrast, long-interval EC-IF-TDCP directly constrains the relative displacement between temporally distant states without accumulating intermediate displacement estimates. Under this approximation, incorporating accurate long-interval constraints increases the penalty for accumulated trajectory errors, thereby suppressing drift without introducing additional independent observation information.

Unlike conventional GNSS Odometry, which limits the time interval of non-consecutive TDCP constraints to 60 s, Relative-PPP imposes no predefined upper limit. For each satellite, the long-interval EC-IF-TDCP factor connects the current state to the state at the reference epoch, defined as the earliest epoch from which carrier phase observations have remained continuously available. A detected cycle slip does not reset the reference epoch as long as carrier phase observations remain available.

\subsubsection{Factors for Temporal Changes}

Cumulative cycle slips remain constant between consecutive epochs unless a new cycle slip occurs. Based on this property, a relative cycle slip factor is introduced to constrain changes in the cumulative cycle slip states between consecutive epochs for each satellite $k$ and frequency $i$ $(i=1,2)$. The corresponding residual is defined as $e^k_{\mathrm{B},t_2,t_1,i}=B^k_{t_2,i}-B^k_{t_1,i}$, and its cost function is expressed as

\begin{equation}
    \left\|e^k_{\mathrm{B},t_2,t_1,i}\right\|^2_{\Omega^k_{\mathrm{B},i}}
    =
    e^k_{\mathrm{B},t_2,t_1,i}\,
    \Omega^k_{\mathrm{B},i}\,
    e^k_{\mathrm{B},t_2,t_1,i}
    \label{cost_relative_cycle_slip}
\end{equation}

where $\Omega^k_{\mathrm{B},i}$ is the information weight, defined as the inverse of the variance of the cycle slip change. Based on the cycle slip detection results from LLI and GF-TDCP, the standard deviation is set to $10^{-3}$ cycles when no cycle slip is detected and 100 cycles when a cycle slip is detected. This strongly constrains changes in the cumulative cycle slip states in the absence of cycle slips, while allowing these states to change when cycle slips are detected.

ZWD is strongly correlated with receiver height and clock bias in GNSS positioning \parencite{hadas2017tropo}. This correlation may lead to unstable estimation when only TDCP measurements are used. To stabilize the estimation, a temporal constraint is also introduced for ZWD between consecutive epochs. The corresponding residual is defined as $e_{\mathrm{ZW},t_2,t_1}=Z_{\mathrm{W},t_2}-Z_{\mathrm{W},t_1}$, and its cost function is expressed as

\begin{equation}
    \left\|e_{\mathrm{ZW},t_2,t_1}\right\|^2_{\Omega_{\mathrm{ZW}}}
    =
    e_{\mathrm{ZW},t_2,t_1}\,
    \Omega_{\mathrm{ZW}}\,
    e_{\mathrm{ZW},t_2,t_1}
    \label{cost_zw}
\end{equation}

where $\Omega_{\mathrm{ZW}}=1/(10^{-4}\,\mathrm{m})^2$ is the information weight. This strongly constrains changes in ZWD between consecutive epochs, thereby stabilizing its estimation.

\subsection{Optimization and Implementation}

Relative-PPP estimates the state variables $\mathcal{X}$ by minimizing the residuals of all factors described above. To reduce the influence of outliers, the Huber robust kernel is applied to both the EC-IF/GF-TDCP and long-interval EC-IF-TDCP factors. The overall optimization problem is formulated as

\begin{equation}
\begin{aligned}
\mathcal{X}^{*}
=\underset{\mathcal{X}}{\operatorname{arg\,min}}
\Biggl\{
\sum_{a\in\mathcal{A}}
\left\|\mathbf{e}_{\mathrm{A},a}\right\|^2_{\boldsymbol{\Omega}_{\mathrm{A},a}}
+
\sum_{\substack{k,\\(t_1,t_2)\in\mathcal{S}}}
\rho_{\mathrm{H}}\left(
\left\|\mathbf{e}^{k}_{\mathrm{ECIFGF},t_2,t_1}\right\|^2_{\boldsymbol{\Omega}^{k}_{\mathrm{ECIFGF}}}
\right)
+
\sum_{\substack{k,\\(t_1,t_2)\in\mathcal{L}}}
\rho_{\mathrm{H}}\left(
\left\|e^{k}_{\mathrm{ECIF},t_2,t_1}\right\|^2_{\Omega^{k}_{\mathrm{ECIF}}}
\right)
\\
+
\sum_{\substack{k,i,\\(t_1,t_2)\in\mathcal{S}}}
\left\|e^{k}_{\mathrm{B},t_2,t_1,i}\right\|^2_{\Omega^{k}_{\mathrm{B},i}}
+
\sum_{(t_1,t_2)\in\mathcal{S}}
\left\|e_{\mathrm{ZW},t_2,t_1}\right\|^2_{\Omega_{\mathrm{ZW}}}
\Biggr\}.
\end{aligned}
\label{argmin}
\end{equation}

Here, $\mathcal{A}$ denotes the set of prior constraints on the initial states, while $\mathbf{e}_{\mathrm{A},a}$ and $\boldsymbol{\Omega}_{\mathrm{A},a}$ are the residual and information matrix of each prior factor. The sets $\mathcal{S}$ and $\mathcal{L}$ represent the epoch pairs connected by consecutive and long-interval TDCP factors, respectively. The function $\rho_{\mathrm{H}}$ denotes the Huber loss \parencite{huber1964} applied to the squared Mahalanobis residual.

The optimization problem in Equation~\eqref{argmin} is solved incrementally using iSAM2 \parencite{isam2}, which updates the state estimates as new GNSS measurements become available. To reduce computational cost, fixed-lag smoothing is employed with a window length of 30 s. States outside this window are marginalized, except for selected historical states retained as keyframes for the long-interval EC-IF-TDCP factors. The method is implemented using GTSAM \parencite{gtsam} and its GNSS extension gtsam\_gnss \parencite{gtsam_gnss}. GNSS measurements and MADOCA-PPP corrections are processed using RTKLIB \parencite{rtklib} and MALIB \parencite{malib}.

\section{Experimental Evaluation}

\begin{figure}[!tbp]
\centering
\includegraphics[width=0.7\textwidth]{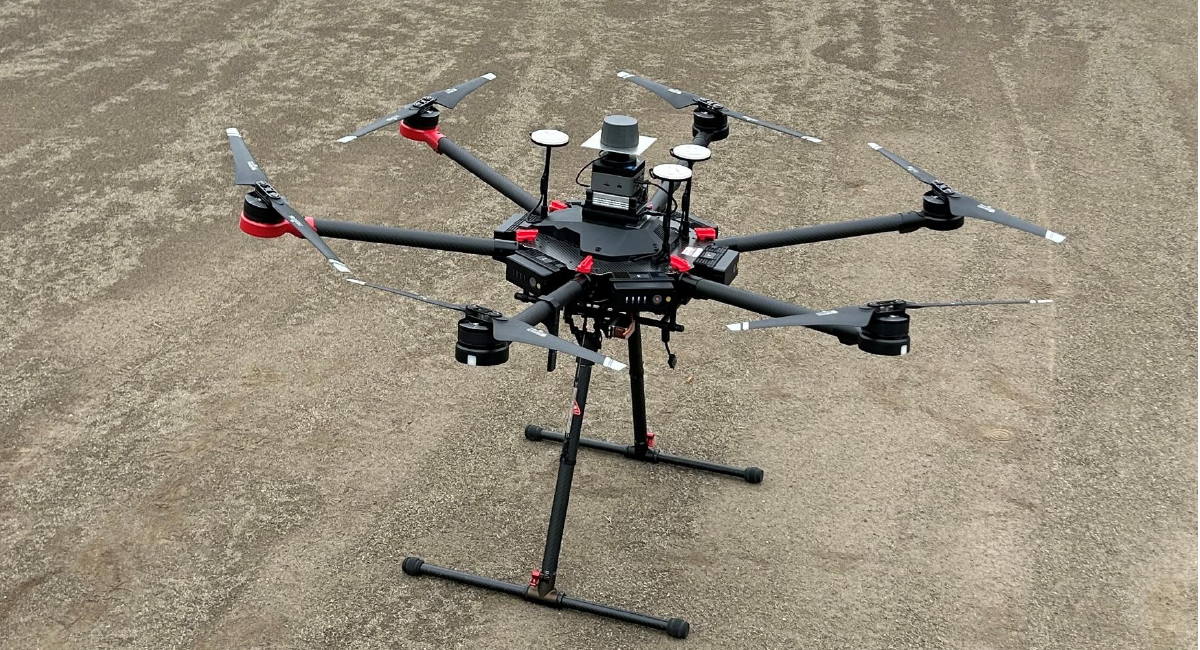}
\caption{UAV platform used for GNSS data collection.}
\label{fig:uav_platform}
\end{figure}

\begin{figure}[!tbp]
\centering
\includegraphics[width=0.9\textwidth]{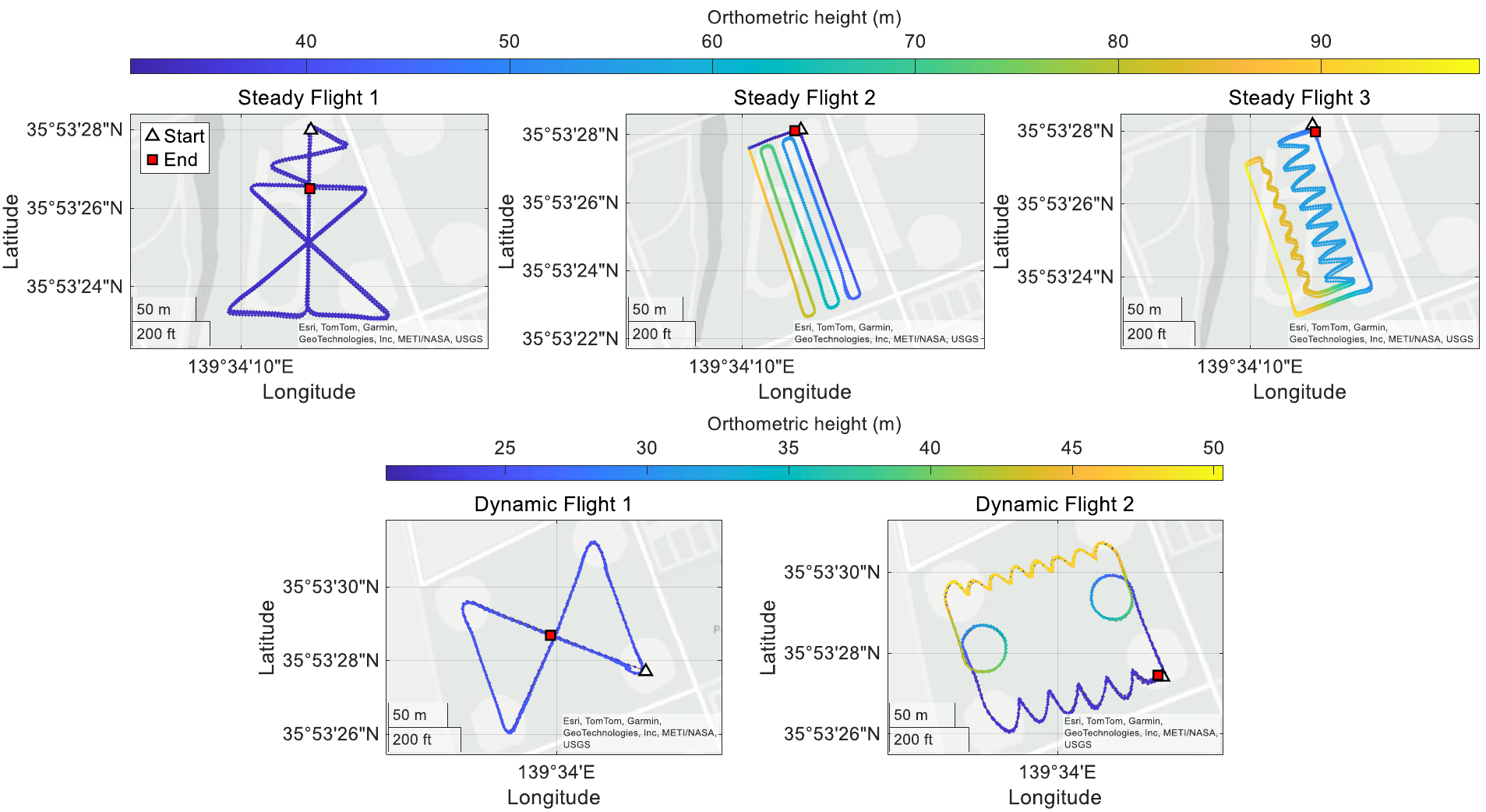}
\caption{UAV flight trajectories used in the evaluation. The upper row shows the three steady flights, while the lower row shows the two dynamic flights. Colors indicate orthometric height, and the start and end points are marked by triangles and squares, respectively.}
\label{fig:flight_trajectories}
\end{figure}

Relative-PPP was evaluated using six datasets collected under three experimental conditions: a static test, steady UAV flights, and dynamic UAV flights. The static dataset consists of approximately 1 h of open-sky GNSS observations recorded with a Septentrio mosaic-X5 receiver. All five UAV flight datasets used in this evaluation are publicly available as part of the UAV GNSS Dataset \parencite{uav_gnss_dataset}. The UAV platform and flight trajectories used in the kinematic tests are shown in Figures~\ref{fig:uav_platform} and \ref{fig:flight_trajectories}, respectively. The steady-flight datasets comprise three UAV flights lasting approximately 28--30 min, also recorded with the mosaic-X5, at speeds up to 3.3 m/s. The dynamic-flight datasets comprise two UAV flights of approximately 20 and 25 min, recorded with a Septentrio AsteRx-i3 D Pro+ receiver, at speeds up to 8.0 m/s. These two flights were designed to induce frequent cycle slips. The first involved repeated acceleration and deceleration, while the second involved repeated sharp turns and circular maneuvers to induce rapid attitude changes. The UAV GNSS observations were originally recorded at 10 Hz and downsampled to 1 Hz for the evaluation. All methods used dual-frequency L1 and L2 observations from GPS, Galileo, GLONASS, and QZSS. To assess robustness to cycle slips, observations were used without elevation-angle or signal-to-noise ratio (SNR) masking.

Relative-PPP was compared with PPP implemented in MALIB \parencite{malib} and conventional GNSS Odometry \parencite{gnss_odometry}. MALIB is based on RTKLIB \parencite{rtklib} and supports PPP using MADOCA-PPP corrections. It was configured to use dual-frequency IF measurements and ZTD estimation, without integer ambiguity resolution. Both Relative-PPP and MALIB used satellite orbit and clock corrections obtained from archived MADOCA-PPP L6E messages provided by the Cabinet Office of Japan. GNSS Odometry was reimplemented based on the algorithm described in the original paper \parencite{gnss_odometry}, with incremental optimization using iSAM2 \parencite{isam2}. It uses broadcast ephemerides, the Klobuchar model \parencite{klobuchar}, and the Saastamoinen model \parencite{saastamoinen} to account for GNSS measurement errors. The time interval of its non-consecutive TDCP constraints was limited to 60 s. Unlike MALIB, which estimates absolute positions, Relative-PPP and GNSS Odometry estimate trajectories relative to the initial position. Accordingly, absolute positioning errors were evaluated for MALIB, whereas relative displacement errors were evaluated for the two TDCP-based methods, using RTK-GNSS fixed solutions \parencite{rtklibexplorer} as ground truth. For both TDCP-based methods, the initial position was constrained to the single point positioning solution at the initial epoch with a prior standard deviation of 3 m in each coordinate direction. To exclude the initial absolute position offset from the evaluation metric, the initial state was retained throughout optimization without marginalization, and the relative displacement at each epoch was calculated as the difference between the current and initial positions jointly estimated at that epoch.

According to the QZSS performance standard, MADOCA-PPP defines convergence using horizontal and vertical accuracy criteria of 0.30 m and 0.50 m (95\%), respectively, while specifying post-convergence kinematic positioning accuracies of 0.12 m and 0.16 m (95\%) \parencite{ps_qzss_005}. Based on these reference values, the horizontal and vertical convergence thresholds for MALIB were set to 0.20 m and 0.30 m, respectively, accounting for differences in observation conditions and processing settings. Following a convergence criterion adopted in previous PPP evaluations \parencite{beidou_pppb2b}, convergence was defined as the first epoch at which both errors remained within their respective thresholds for at least 5 min.

\subsection{Static Test}
\subsubsection{Error Compensation Performance}

\begin{figure}[!tbp]
  \centering
  \includegraphics[width=\textwidth]{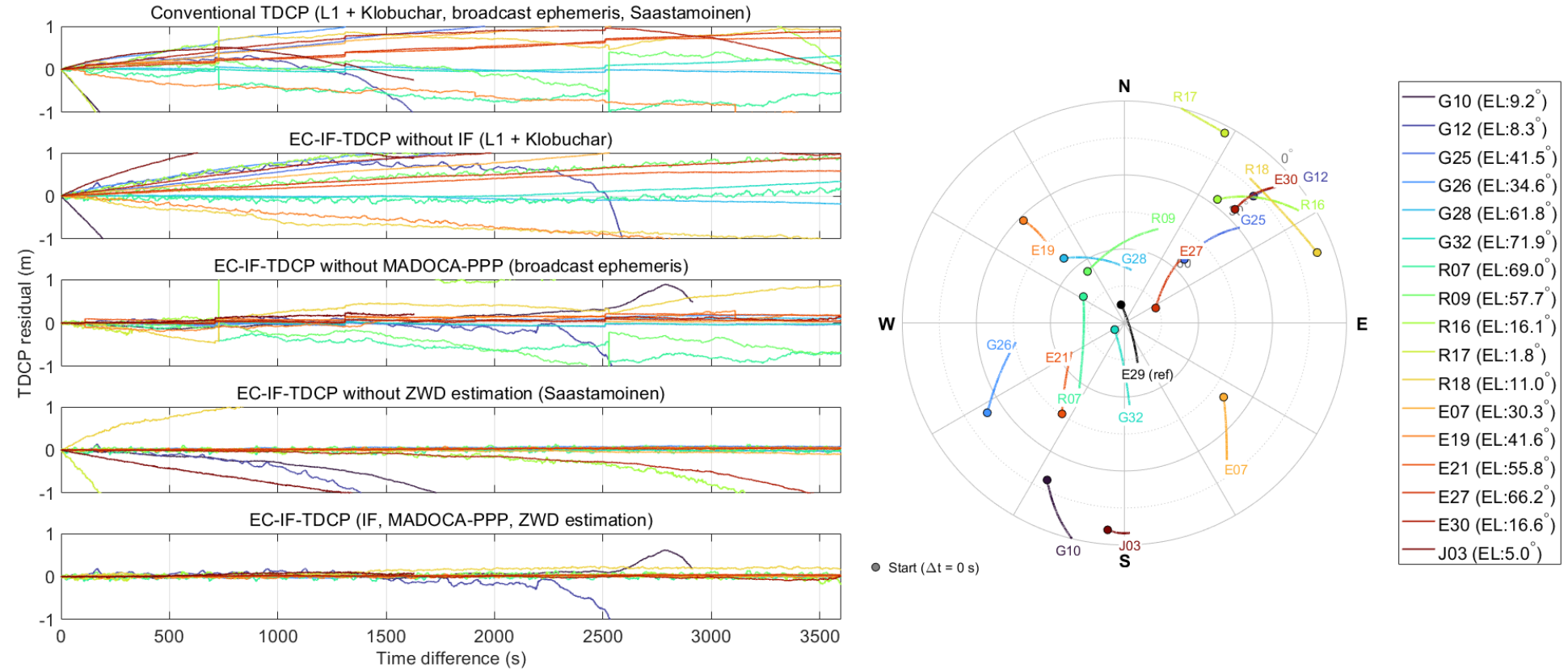}
  \caption{TDCP residuals and satellite skyplot in the static test. The five panels on the left show the residuals of conventional TDCP, three variants of EC-IF-TDCP in which individual error compensation components are replaced with conventional error correction methods, and the proposed EC-IF-TDCP. The proposed EC-IF-TDCP achieves substantially smaller residuals than the other configurations, even for low-elevation satellites and over long time intervals.}
  \label{res_tdcp}
\end{figure}

The static test first examines whether the proposed error compensation keeps TDCP accurate as the time interval between epochs increases. The residuals were calculated by subtracting the geometric range changes, computed from the ground-truth receiver position, from the corresponding TDCP measurements. To eliminate the receiver clock bias, the residuals were then differenced between satellites using the satellite with the highest elevation angle as the reference. Figure~\ref{res_tdcp} shows the resulting residuals as a function of the time interval $\Delta t=t_2-t_1$, together with the satellite skyplot. For conventional TDCP, the residual magnitude generally increases with the time interval, even for high-elevation satellites. This increase is particularly pronounced for low-elevation satellites, with the residual of G12, whose elevation angle gradually decreases to $0^\circ$, reaching approximately $-140$ m at 2600 s. 

To examine the contribution of each error compensation component, three variants of EC-IF-TDCP were evaluated by independently replacing one component at a time. Replacing the IF combination with L1 measurements corrected using the Klobuchar model results in relatively small residuals for a few high-elevation satellites, such as G28, G32, and R07, but substantially larger residuals for most other satellites. The use of broadcast ephemerides instead of MADOCA-PPP corrections introduces discontinuous jumps in the residuals due to ephemeris updates. Replacing ZWD estimation with the Saastamoinen model results in large residuals, particularly for satellites with mean elevation angles below $20^\circ$. In contrast, the proposed EC-IF-TDCP keeps the residuals of most satellites within $\pm0.2$ m even over time intervals approaching 1 h. For G12, the residual at 2600 s is reduced from approximately $-140$ m for conventional TDCP to $-1.7$ m for EC-IF-TDCP. These results demonstrate that the combined error compensation enables accurate TDCP constraints between epochs separated by long time intervals, supporting effective drift suppression in Relative-PPP.

\subsubsection{Positioning Accuracy}
\begin{figure}[!tbp]
    \centering
    \includegraphics[width=0.7\textwidth]{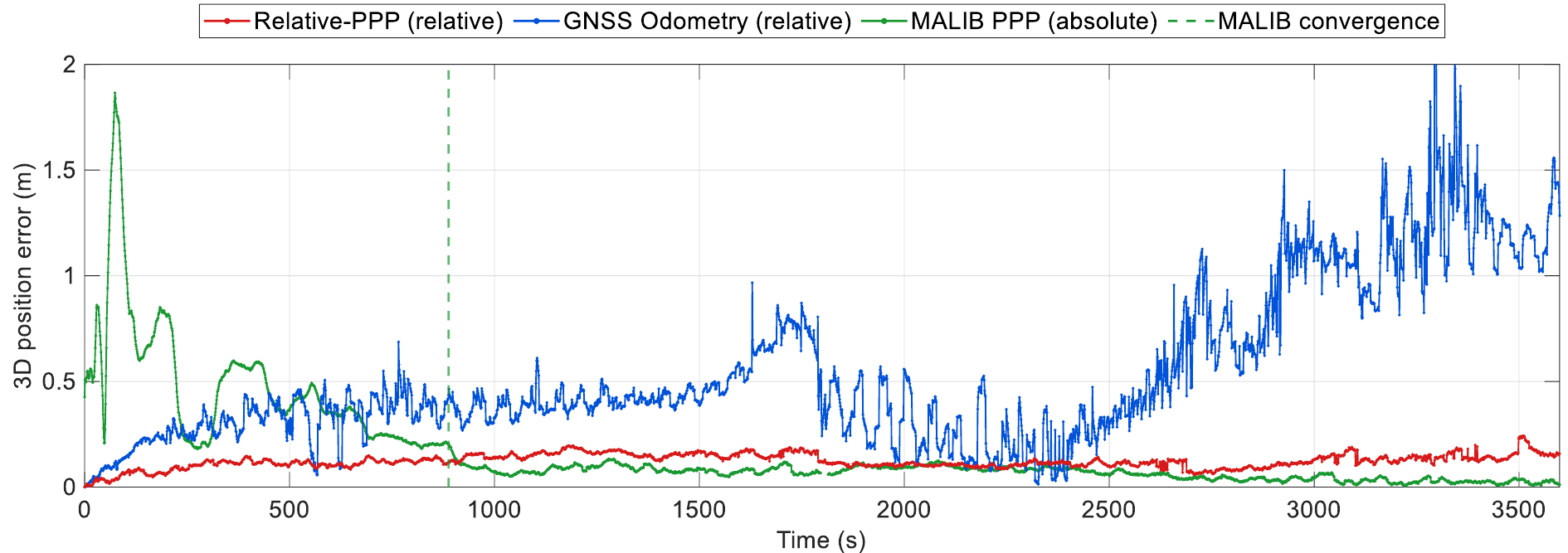}
    \caption{3D relative position errors of Relative-PPP and GNSS Odometry, and 3D absolute position errors of MALIB during the static test.}
    \label{err_static}

    \vspace{0.75\floatsep}
    \captionof{table}{Positioning error statistics in the static test.}
    \label{tab:static_accuracy}
    \small
    \setlength{\tabcolsep}{3pt}
    \renewcommand{\arraystretch}{0.95}
    \begin{tabular*}{\linewidth}{@{\extracolsep{\fill}}p{1.5cm}lccccc@{}}
        \hline
        \multirow[c]{2}{*}{Dataset} & \multirow[c]{2}{*}{Method} & \multicolumn{4}{c}{RMS (m)} & Max.\ (m) \\
        \cline{3-6}
        & & 3D & East & North & Up & 3D \\
        \hline
        \multirow[c]{4}{=}{Static}
        & Relative-PPP & 0.127 & 0.085 & 0.051 & 0.079 & 0.242 \\
        & GNSS Odometry & 0.656 & 0.449 & 0.237 & 0.415 & 2.417 \\
        & MALIB & 0.287 & 0.134 & 0.058 & 0.247 & 1.866 \\
        & MALIB after convergence & \textbf{0.073} & \textbf{0.055} & \textbf{0.032} & \textbf{0.035} & \textbf{0.203} \\
        \hline
    \end{tabular*}
\end{figure}

Figure~\ref{err_static} compares the 3D position errors of the three methods during the 1 h static test, while Table~\ref{tab:static_accuracy} summarizes the corresponding error statistics. Relative-PPP and GNSS Odometry are evaluated in terms of relative position errors, whereas MALIB is evaluated in terms of absolute position errors. GNSS Odometry exhibits accumulated drift, particularly during the latter half of the test, with a 3D root mean square (RMS) error of 0.656 m and a maximum error of 2.417 m. MALIB requires 888 s to converge, achieving a 3D RMS error of 0.287 m over the entire test and 0.073 m after convergence. In contrast, Relative-PPP achieves a 3D RMS error of 0.127 m and a maximum error of 0.242 m over the entire test without requiring a convergence period.

\subsubsection{Cycle Slip Estimation Performance}
Because the true cycle slip values are unknown in actual GNSS observations, six artificial cycle slip events were injected into the carrier phase observations of the 1 h static dataset to evaluate the estimation accuracy directly. Slips of $+1$ or $-1$ cycle were injected at different epochs for six satellites, affecting either one or both of the L1 and L2 frequencies, while leaving the original LLI values unchanged. Relative-PPP detected the injected slips using GF-TDCP and estimated their cumulative values without prior knowledge of the affected satellites, injection epochs, or slip magnitudes.

\begin{figure}[!tbp]
    \centering
    \includegraphics[width=\textwidth]{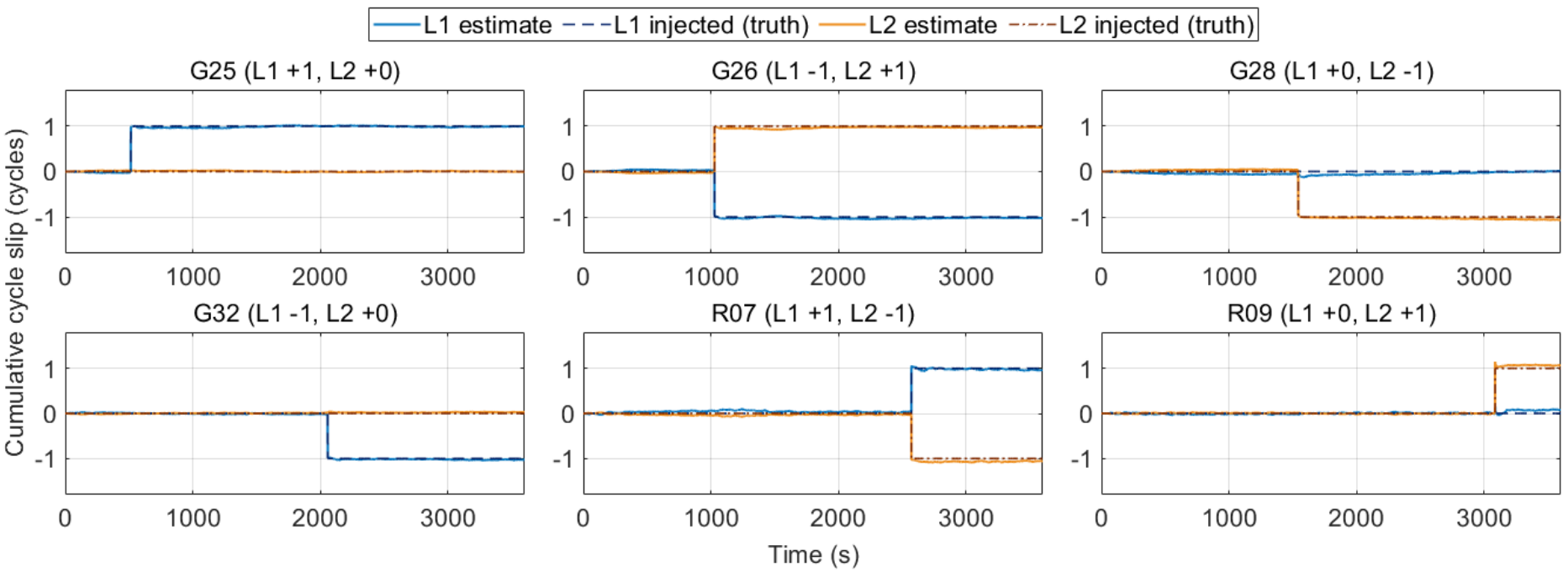}
    \caption{Comparison of injected and estimated cumulative cycle slips for six satellites in the static test.}
    \label{fig:cycle_slip_estimation}
\end{figure}

\begin{figure}[!tbp]
    \centering
    \includegraphics[width=0.7\textwidth]{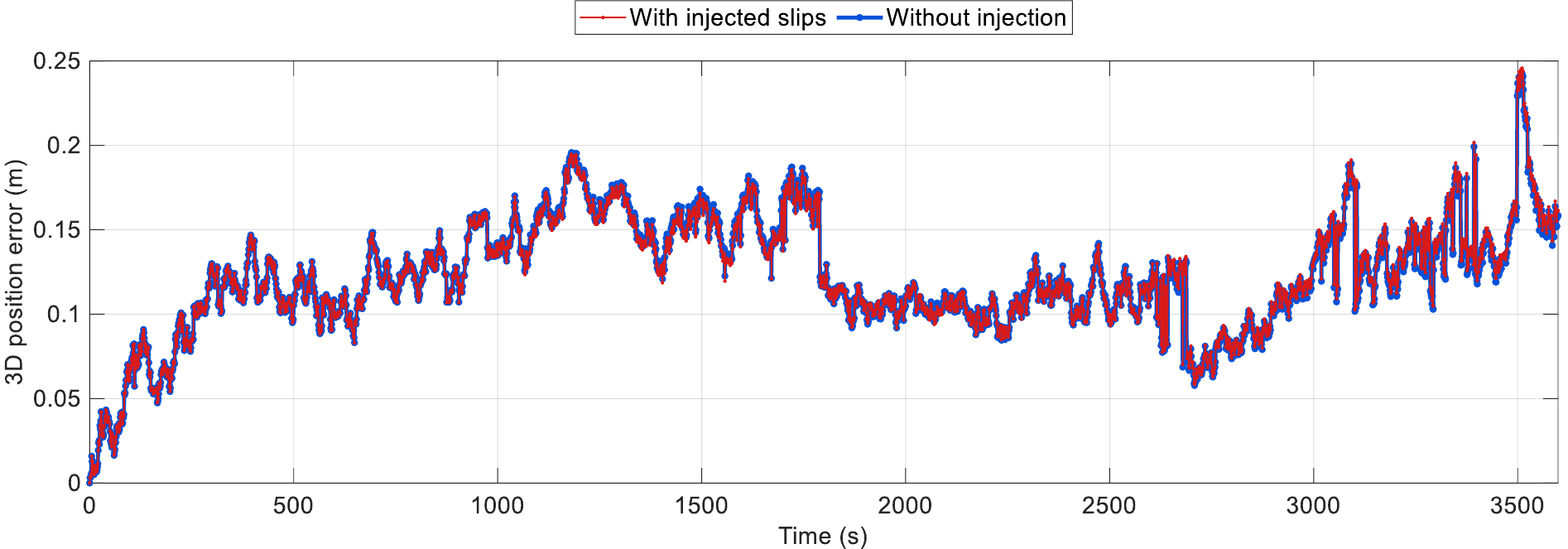}
    \caption{3D position errors of Relative-PPP with and without artificial cycle slip injection in the static test.}
    \label{fig:cycle_slip_position_error}
\end{figure}

Figure~\ref{fig:cycle_slip_estimation} compares the estimated cumulative cycle slips with the injected values for all six satellites, while Figure~\ref{fig:cycle_slip_position_error} shows the 3D position errors with and without cycle slip injection. As shown in these figures, the estimated cycle slips closely match the injected values at both frequencies, and the two position error time series nearly overlap throughout the test. These results demonstrate that Relative-PPP accurately estimates cumulative cycle slips without degrading positioning accuracy.

\renewcommand{\topfraction}{0.82}
\renewcommand{\textfraction}{0.15}
\setcounter{topnumber}{3}
\setcounter{totalnumber}{3}

\subsection{UAV Flight Test}
\subsubsection{Steady Flights}
\begin{figure}[tb]
    \centering
    \includegraphics[width=0.8\textwidth]{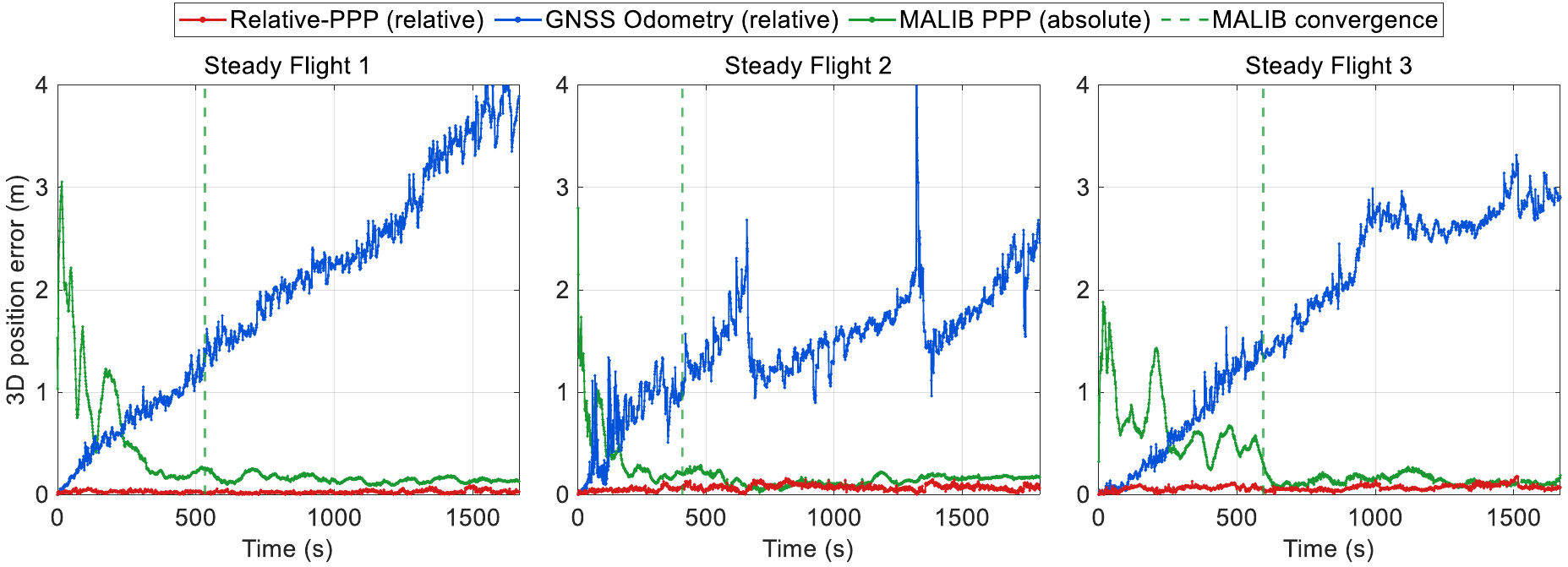}
    \caption{3D relative position errors of Relative-PPP and GNSS Odometry, and 3D absolute position errors of MALIB during the steady UAV flights.}
    \label{err_normal}

    \vspace{0.75\floatsep}
    \captionof{table}{Positioning error statistics in the steady UAV flights.}
    \label{tab:normal_accuracy}
    \small
    \setlength{\tabcolsep}{3pt}
    \renewcommand{\arraystretch}{0.95}
    \begin{tabular*}{\linewidth}{@{\extracolsep{\fill}}p{1.5cm}lccccc@{}}
        \hline
        \multirow[c]{2}{*}{Flight} & \multirow[c]{2}{*}{Method} & \multicolumn{4}{c}{RMS (m)} & Max.\ (m) \\
        \cline{3-6}
        & & 3D & East & North & Up & 3D \\
        \hline
        \multirow[c]{4}{=}{Steady Flight 1}
        & Relative-PPP & \textbf{0.031} & \textbf{0.013} & \textbf{0.015} & \textbf{0.024} & \textbf{0.092} \\
        & GNSS Odometry & 2.240 & 0.543 & 0.473 & 2.122 & 4.238 \\
        & MALIB & 0.562 & 0.205 & 0.171 & 0.495 & 3.055 \\
        & MALIB after convergence & 0.155 & 0.121 & 0.040 & 0.089 & 0.259 \\
        \hline
        \multirow[c]{4}{=}{Steady Flight 2}
        & Relative-PPP & \textbf{0.074} & \textbf{0.014} & \textbf{0.025} & \textbf{0.068} & \textbf{0.160} \\
        & GNSS Odometry & 1.538 & 0.490 & 0.462 & 1.382 & 5.419 \\
        & MALIB & 0.301 & 0.152 & 0.064 & 0.252 & 2.800 \\
        & MALIB after convergence & 0.152 & 0.119 & 0.042 & 0.085 & 0.287 \\
        \hline
        \multirow[c]{4}{=}{Steady Flight 3}
        & Relative-PPP & \textbf{0.072} & \textbf{0.047} & \textbf{0.033} & \textbf{0.043} & \textbf{0.179} \\
        & GNSS Odometry & 2.039 & 0.380 & 0.374 & 1.968 & 3.317 \\
        & MALIB & 0.474 & 0.205 & 0.145 & 0.403 & 1.881 \\
        & MALIB after convergence & 0.146 & 0.078 & 0.055 & 0.111 & 0.308 \\
        \hline
    \end{tabular*}
\end{figure}

The steady flights evaluate whether the accuracy observed in the static test is retained on a moving platform, where cycle slips occur naturally. Figure~\ref{err_normal} compares the 3D position errors of the three methods during the steady UAV flights, while Table~\ref{tab:normal_accuracy} summarizes the corresponding error statistics. Relative-PPP achieves 3D RMS errors of 0.031, 0.074, and 0.072 m for Steady Flights 1, 2, and 3, respectively, with corresponding maximum errors of 0.092, 0.160, and 0.179 m. In contrast, GNSS Odometry exhibits substantial accumulated drift, with 3D RMS errors ranging from 1.538 to 2.240 m and maximum errors from 3.317 to 5.419 m. MALIB achieves 3D RMS errors ranging from 0.301 to 0.562 m over the entire flights and from 0.146 to 0.155 m after convergence.

\begin{figure}[tb]
    \centering
    \includegraphics[width=0.8\textwidth]{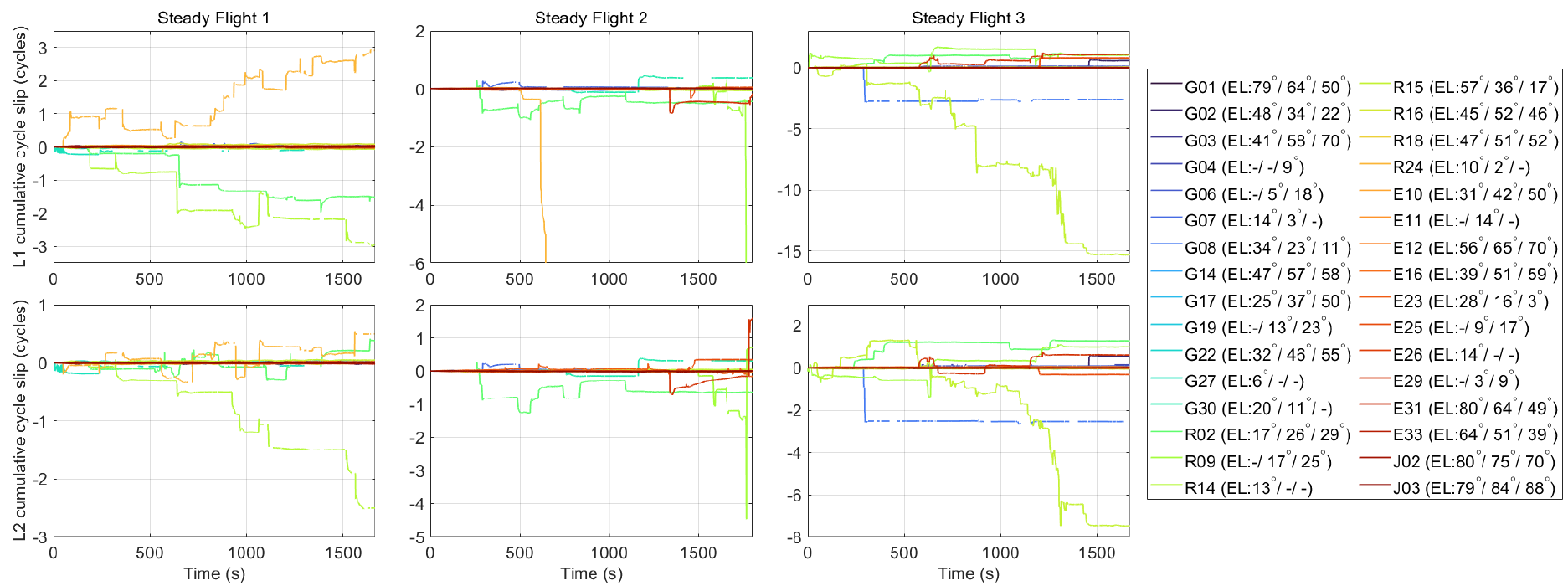}
    \caption{Estimated cumulative cycle slips during the three steady UAV flights.}
    \label{fig:slips_normal}
\end{figure}

Figure~\ref{fig:slips_normal} shows the estimated cumulative cycle slips at the L1 and L2 frequencies during the three steady flights. Changes in the cumulative cycle slip estimates are mainly observed for satellites with low mean elevation angles. In particular, Steady Flight 3, which includes slalom maneuvers, exhibits frequent stepwise changes and large cumulative cycle slips, reaching approximately $-15$ cycles at L1 and $-7.5$ cycles at L2. Despite these cycle slips, Relative-PPP consistently maintains maximum 3D errors below 0.18 m across all three flights.

\subsubsection{Dynamic Flights}
\begin{figure}[tb]
    \centering
    \includegraphics[width=0.8\textwidth]{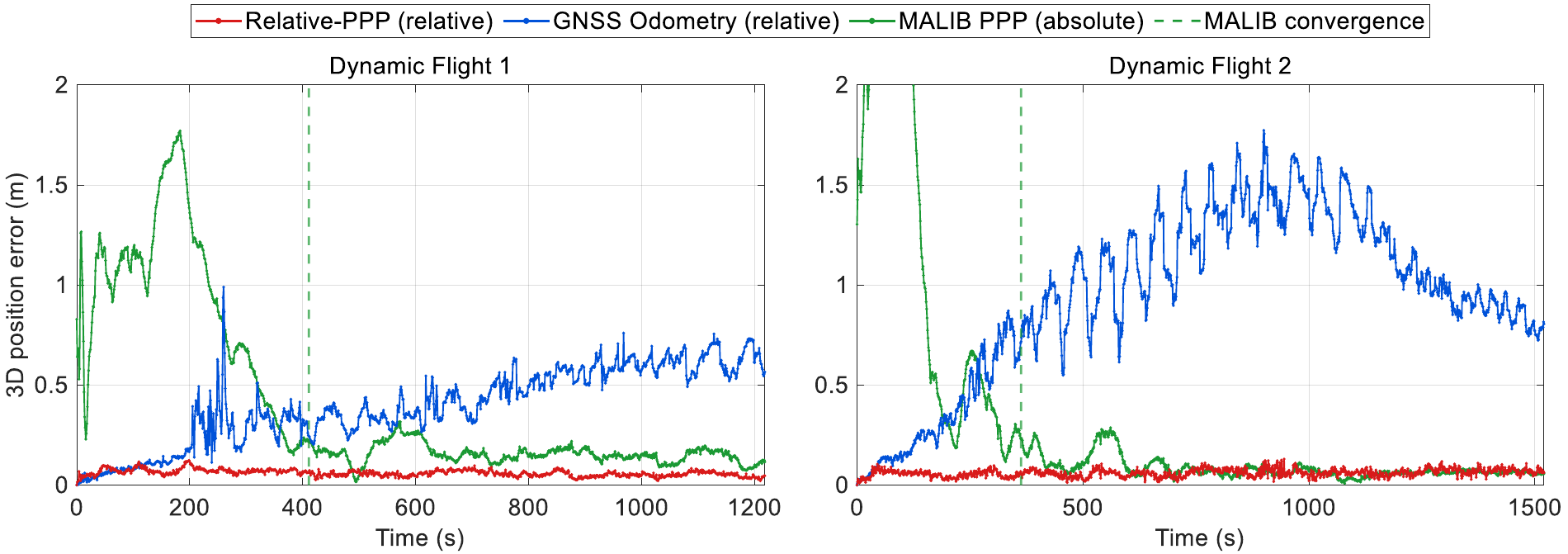}
    \caption{3D relative position errors of Relative-PPP and GNSS Odometry, and 3D absolute position errors of MALIB during the dynamic UAV flights.}
    \label{err_high_dynamics}

    \vspace{0.75\floatsep}
    \captionof{table}{Positioning error statistics in the dynamic UAV flights.}
    \label{tab:high_dynamics_accuracy}
    \small
    \setlength{\tabcolsep}{3pt}
    \renewcommand{\arraystretch}{0.95}
    \begin{tabular*}{\linewidth}{@{\extracolsep{\fill}}p{1.5cm}lccccc@{}}
        \hline
        \multirow[c]{2}{*}{Flight} & \multirow[c]{2}{*}{Method} & \multicolumn{4}{c}{RMS (m)} & Max.\ (m) \\
        \cline{3-6}
        & & 3D & East & North & Up & 3D \\
        \hline
        \multirow[c]{4}{=}{Dynamic Flight 1}
        & Relative-PPP & \textbf{0.062} & \textbf{0.049} & \textbf{0.027} & \textbf{0.028} & \textbf{0.123} \\
        & GNSS Odometry & 0.441 & 0.225 & 0.320 & 0.203 & 0.990 \\
        & MALIB & 0.596 & 0.160 & 0.211 & 0.534 & 1.770 \\
        & MALIB after convergence & 0.162 & 0.083 & 0.040 & 0.133 & 0.317 \\
        \hline
        \multirow[c]{4}{=}{Dynamic Flight 2}
        & Relative-PPP & \textbf{0.064} & \textbf{0.012} & \textbf{0.034} & \textbf{0.052} & \textbf{0.130} \\
        & GNSS Odometry & 1.038 & 0.226 & 0.212 & 0.991 & 1.773 \\
        & MALIB & 0.845 & 0.135 & 0.194 & 0.811 & 3.823 \\
        & MALIB after convergence & 0.098 & 0.048 & 0.042 & 0.075 & 0.287 \\
        \hline
    \end{tabular*}
\end{figure}

The dynamic flights examine whether aggressive maneuvers degrade cycle slip estimation and, consequently, positioning accuracy. Figure~\ref{err_high_dynamics} compares the 3D position errors of the three methods, while Table~\ref{tab:high_dynamics_accuracy} summarizes the corresponding error statistics. Relative-PPP maintains 3D RMS errors of 0.062 and 0.064 m for Dynamic Flights 1 and 2, respectively, with corresponding maximum errors of 0.123 and 0.130 m. In contrast, GNSS Odometry exhibits accumulated drift, with 3D RMS errors of 0.441 and 1.038 m and maximum errors of 0.990 and 1.773 m, respectively. MALIB achieves 3D RMS errors of 0.596 and 0.845 m over the entire flights, which decrease to 0.162 and 0.098 m after convergence but remain higher than those of Relative-PPP.

\begin{figure}[tb]
    \centering
    \includegraphics[width=0.8\textwidth]{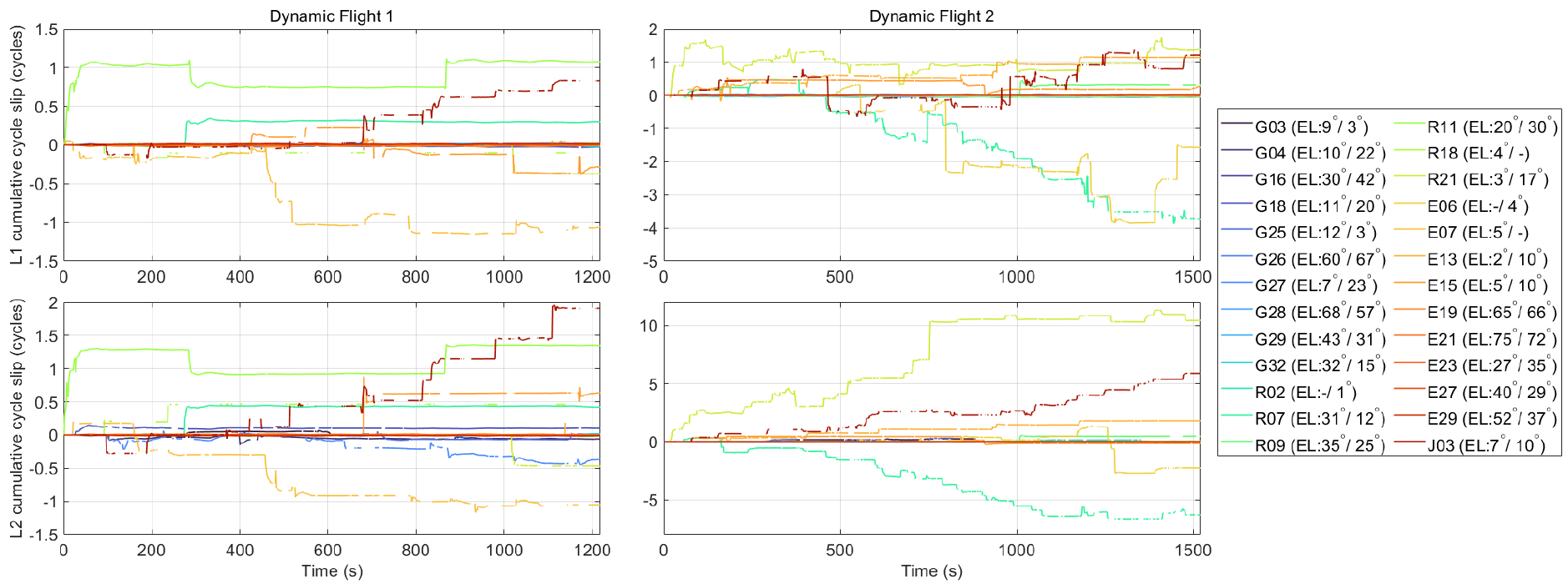}
    \caption{Estimated cumulative cycle slips during the two dynamic UAV flights.}
    \label{fig:slips_high_dynamics}
\end{figure}

Figure~\ref{fig:slips_high_dynamics} shows the estimated cumulative cycle slips at the L1 and L2 frequencies during the two dynamic flights. As in the steady flights, changes in the cumulative cycle slip estimates are mainly observed for satellites with low mean elevation angles. Dynamic Flight 1, which involved repeated rapid acceleration and deceleration, exhibits relatively small changes in the cumulative cycle slip estimates. In contrast, Dynamic Flight 2, which involved repeated sharp turns and rapid attitude changes, exhibits more pronounced stepwise changes, particularly at the L2 frequency, where the cumulative estimates reach approximately 11 cycles. Even under these aggressive maneuvers, Relative-PPP maintains positioning accuracy comparable to that achieved in the steady flights.

\begin{figure}[tb]
\centering
\includegraphics[width=0.8\textwidth]{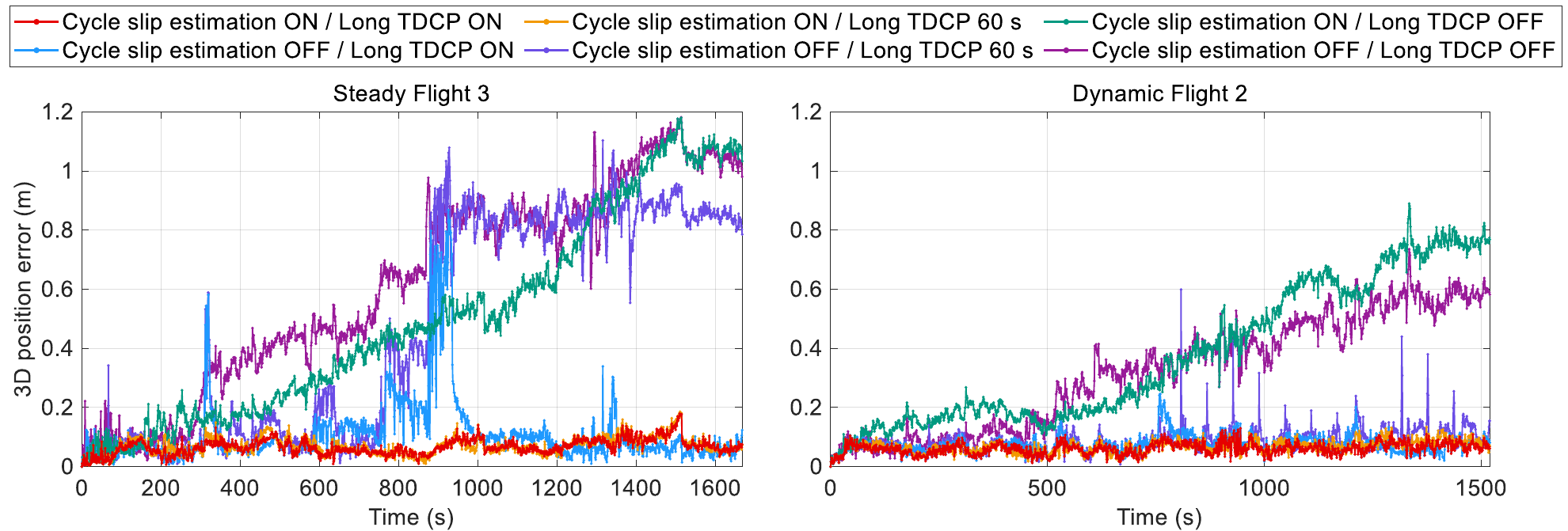}
\caption{3D relative position errors for six configurations combining cumulative cycle slip estimation with three settings for long-interval EC-IF-TDCP constraints during Steady Flight 3 and Dynamic Flight 2.}
\label{fig:ablation}
\end{figure}

\subsection{Ablation Study}
Relative-PPP relies on two components: the long-interval EC-IF-TDCP factors, which constrain states separated by long time intervals, and the two-dimensional EC-IF/GF-TDCP factors, which enable separate estimation of cumulative cycle slips at the L1 and L2 frequencies. To isolate their contributions and examine the effect of the time interval limit, six configurations were evaluated. For both cases with and without cumulative cycle slip estimation, long-interval EC-IF-TDCP constraints were either imposed without an upper limit, limited to 60 s, or omitted entirely. When the 60 s upper limit is imposed, the earliest available epoch within the preceding 60 s is selected as the reference epoch for each satellite. For this evaluation, Steady Flight 3 and Dynamic Flight 2 were selected because frequent changes in the cumulative cycle slip estimates were observed, as shown in Figures~\ref{fig:slips_normal} and \ref{fig:slips_high_dynamics}.

Figure~\ref{fig:ablation} compares the 3D relative position errors of the six configurations for both flights. Without long-interval EC-IF-TDCP constraints, positioning errors increase over time both with and without cumulative cycle slip estimation. Introducing long-interval constraints suppresses accumulated drift, although sudden increases in positioning error are observed when cumulative cycle slip estimation is disabled, despite the use of the Huber robust kernel. Combining both components maintains low positioning errors throughout both flights, demonstrating their complementary roles in achieving accurate and robust trajectory estimation. Among the six configurations, Relative-PPP achieves the lowest 3D RMS errors of 0.072 and 0.064 m for Steady Flight 3 and Dynamic Flight 2, respectively. Imposing the 60 s upper limit increases these errors only slightly to 0.075 and 0.070 m, respectively.

\subsection{Computational Efficiency}
Although the configurations with and without the 60 s upper limit yield similar positioning accuracy when cumulative cycle slip estimation is enabled, their computational costs differ substantially under the adopted reference epoch selection strategies. The computational efficiency of both configurations was evaluated on a general-purpose CPU (Intel Core i7-10700K) with 64 GB of RAM, without GPU acceleration. Table~\ref{tab:processing_time} summarizes the mean and maximum processing times per epoch across all six datasets. Relative-PPP achieves a mean processing time below 0.038 s for all datasets, with a maximum of 0.175 s. In contrast, the evaluated configuration with the 60 s upper limit requires mean processing times ranging from 1.52 to 3.63 s.

In the iSAM2-based fixed-lag smoother, historical states are marginalized to limit the size of the optimization problem \parencite{isam2,factorgraphs}. Under the adopted sliding reference epoch selection strategy with the 60 s upper limit, every state within the preceding 60 s may become a reference state at a later epoch and must therefore be retained. Through long-interval EC-IF-TDCP factors and factors resulting from previous marginalization steps, the marginalization of older states introduces increasingly dense dependencies among the retained states, including the satellite-specific cumulative cycle slip states defined at each epoch. This substantially increases the computational cost of subsequent incremental updates. In contrast, Relative-PPP retains the same reference states over extended periods, allowing intermediate states to be marginalized while maintaining a sparser factor graph. Relative-PPP thus enables real-time processing while maintaining positioning accuracy. These results reflect the computational costs associated with the evaluated reference epoch selection strategies rather than an inherent computational disadvantage of imposing a 60 s upper limit.

\begin{table}[tb]
    \centering
    \caption{Processing times per epoch with and without the 60 s upper limit on long-interval EC-IF-TDCP constraints.}
    \label{tab:processing_time}
    \small
    \setlength{\tabcolsep}{3pt}
    \begin{tabular*}{\linewidth}{@{\extracolsep{\fill}}lcccc@{}}
        \hline
        \multirow{2}{*}{Dataset}
        & \multicolumn{2}{c}{No upper limit}
        & \multicolumn{2}{c}{60 s upper limit} \\
        \cline{2-5}
        & Mean (s) & Max. (s) & Mean (s) & Max. (s) \\
        \hline
        Static                 & \textbf{0.021} & \textbf{0.078} & 2.319 & 3.466 \\
        Steady Flight 1        & \textbf{0.035} & \textbf{0.134} & 3.631 & 5.294 \\
        Steady Flight 2        & \textbf{0.032} & \textbf{0.083} & 3.516 & 5.014 \\
        Steady Flight 3        & \textbf{0.032} & \textbf{0.083} & 2.833 & 4.276 \\
        Dynamic Flight 1 & \textbf{0.034} & \textbf{0.175} & 1.558 & 2.911 \\
        Dynamic Flight 2 & \textbf{0.037} & \textbf{0.162} & 1.516 & 2.504 \\
        \hline
    \end{tabular*}
\end{table}

\section{Conclusion}
This paper proposed Relative-PPP, a real-time trajectory estimation method using TDCP measurements from a single GNSS receiver. The method combines long-interval EC-IF-TDCP constraints with frequency-specific cumulative cycle slip estimation to suppress drift without discarding observations affected by cycle slips. Relative-PPP was evaluated using a 1 h static dataset and five publicly available UAV flight datasets. In the static test, EC-IF-TDCP residuals remained within approximately $\pm 0.2$ m for most satellites over time intervals approaching 1 h, and the maximum 3D relative position error was 0.242 m without requiring initial convergence. Artificial cycle slip experiments confirmed accurate estimation of the injected slip magnitudes at both frequencies without noticeable degradation in positioning accuracy. Across all five UAV flights, Relative-PPP achieved 3D RMS errors below 0.08 m and maximum errors below 0.18 m. The ablation study demonstrated the complementary roles of long-interval constraints and cumulative cycle slip estimation. Furthermore, retaining the same reference states over extended periods substantially reduced computational cost compared with the evaluated sliding reference epoch selection strategy with a 60 s upper limit, while maintaining comparable positioning accuracy. The mean processing time was below 38 ms per epoch across all six datasets, with a maximum of 175 ms, demonstrating the feasibility of real-time trajectory estimation.




\section*{Data Availability}
The five UAV GNSS datasets used in this study are publicly available at \url{https://github.com/DaikiNiimi/uav-gnss-dataset}.

\section*{Conflict of Interest}
The authors declare no conflicts of interest.

\printbibliography[title=References]

@collection{gnss_general,
  editor    = {Teunissen, Peter J. G. and Montenbruck, Oliver},
  title     = {Springer Handbook of Global Navigation Satellite Systems},
  publisher = {Springer},
  address   = {Cham},
  year      = {2017},
  doi       = {10.1007/978-3-319-42928-1}
}

@article{ppp1,
  author  = {Zumberge, J. F. and Heflin, M. B. and Jefferson, D. C. and Watkins, M. M. and Webb, F. H.},
  title   = {Precise point positioning for the efficient and robust analysis of {GPS} data from large networks},
  journal = {Journal of Geophysical Research: Solid Earth},
  volume  = {102},
  number  = {B3},
  pages   = {5005--5017},
  year    = {1997},
  doi     = {10.1029/96JB03860}
}

@article{ppp2,
  author  = {Kouba, Jan and H{\'e}roux, Pierre},
  title   = {Precise point positioning using {IGS} orbit and clock products},
  journal = {GPS Solutions},
  volume  = {5},
  number  = {2},
  pages   = {12--28},
  year    = {2001},
  doi     = {10.1007/PL00012883}
}

@article{ppp_converge,
  author  = {Choy, Suelynn and Bisnath, Sunil and Rizos, Chris},
  title   = {Uncovering common misconceptions in {GNSS} precise point positioning and its future prospect},
  journal = {GPS Solutions},
  volume  = {21},
  number  = {1},
  pages   = {13--22},
  year    = {2017},
  doi     = {10.1007/s10291-016-0545-x}
}

@article{tr-rtk,
  author  = {Suzuki, Taro},
  title   = {Time-relative {RTK-GNSS}: {GNSS} loop closure in pose graph optimization},
  journal = {IEEE Robotics and Automation Letters},
  volume  = {5},
  number  = {3},
  pages   = {4735--4742},
  year    = {2020},
  doi     = {10.1109/LRA.2020.3003861}
}

@article{gnss_odometry,
  author  = {Suzuki, Taro},
  title   = {{GNSS} odometry: Precise trajectory estimation based on carrier phase cycle slip estimation},
  journal = {IEEE Robotics and Automation Letters},
  volume  = {7},
  number  = {3},
  pages   = {7319--7326},
  year    = {2022},
  doi     = {10.1109/LRA.2022.3182795}
}

@article{tdcp_general1,
  author  = {van Graas, Frank and Soloviev, Andrey},
  title   = {Precise velocity estimation using a stand-alone {GPS} receiver},
  journal = {NAVIGATION: Journal of The Institute of Navigation},
  volume  = {51},
  number  = {4},
  pages   = {283--292},
  year    = {2004},
  doi     = {10.1002/j.2161-4296.2004.tb00359.x}
}

@article{tdcp_general2,
  author  = {Freda, Pierluigi and Angrisano, Antonio and Gaglione, Salvatore and Troisi, Salvatore},
  title   = {Time-differenced carrier phases technique for precise {GNSS} velocity estimation},
  journal = {GPS Solutions},
  volume  = {19},
  number  = {2},
  pages   = {335--341},
  year    = {2015},
  doi     = {10.1007/s10291-014-0425-1}
}

@article{madoca,
  author  = {Kawate, Kaori and Igarashi, Yuki and Yamada, Hideki and Akiyama, Kyohei and Okeya, Masato and Takiguchi, Hiroshi and Murata, Masaya and Sasaki, Toshitaka and Matsushita, Saya and Miyoshi, Shoh and Miyoshi, Motoyuki and Kogure, Satoshi},
  title   = {{MADOCA}: Japanese precise orbit and clock determination tool for {GNSS}},
  journal = {Advances in Space Research},
  volume  = {71},
  number  = {10},
  pages   = {3927--3950},
  year    = {2023},
  doi     = {10.1016/j.asr.2023.01.060}
}

@inproceedings{doppler_vel,
  author    = {Serrano, Luis and Kim, Don and Langley, Richard B. and Itani, Kenji and Ueno, Mami},
  title     = {A {GPS} velocity sensor: How accurate can it be? -- A first look},
  booktitle = {Proceedings of the 2004 National Technical Meeting of The Institute of Navigation (ION NTM 2004)},
  address   = {San Diego, CA, USA},
  pages     = {875--885},
  year      = {2004}
}

@ARTICLE{tdcp_urban,
  author={Bai, Xiwei and Wen, Weisong and Hsu, Li-Ta},
  journal={IEEE Transactions on Aerospace and Electronic Systems}, 
  title={Time-Correlated Window-Carrier-Phase-Aided {GNSS} Positioning Using Factor Graph Optimization for Urban Positioning}, 
  year={2022},
  volume={58},
  number={4},
  pages={3370--3384},
  doi={10.1109/TAES.2022.3149730}}

@article{tdcp_smartphone1,
  author  = {Angrisano, Antonio and Cappello, Giovanni and Del Pizzo, Silvio and Gaglione, Salvatore},
  title   = {Time-differenced carrier phase technique for precise velocity estimation on an {Android} smartphone},
  journal = {Sensors},
  volume  = {22},
  number  = {21},
  pages   = {8514},
  year    = {2022},
  doi     = {10.3390/s22218514}
}

@article{tdcp_smartphone2,
  title={Precise position estimation using smartphone raw {GNSS} data based on two-step optimization},
  author={Suzuki, Taro},
  journal={Sensors},
  volume={23},
  number={3},
  pages={1205},
  year={2023},
  doi={10.3390/s23031205}
}

@incollection{saastamoinen,
  author    = {Saastamoinen, J.},
  title     = {Atmospheric correction for the troposphere and stratosphere in radio ranging satellites},
  booktitle = {The Use of Artificial Satellites for Geodesy},
  editor    = {Henriksen, S. W. and Mancini, A. and Chovitz, B. H.},
  series    = {Geophysical Monograph Series},
  volume    = {15},
  publisher = {American Geophysical Union},
  address   = {Washington, DC},
  pages     = {247--251},
  year      = {1972},
  doi       = {10.1029/GM015p0247}
}

@article{klobuchar,
  author  = {Klobuchar, John A.},
  title   = {Ionospheric time-delay algorithm for single-frequency {GPS} users},
  journal = {IEEE Transactions on Aerospace and Electronic Systems},
  volume  = {23},
  number  = {3},
  pages   = {325--331},
  year    = {1987},
  doi     = {10.1109/TAES.1987.310829}
}

@article{niel,
  author  = {Niell, A. E.},
  title   = {Global mapping functions for the atmosphere delay at radio wavelengths},
  journal = {Journal of Geophysical Research: Solid Earth},
  volume  = {101},
  number  = {B2},
  pages   = {3227--3246},
  year    = {1996},
  doi     = {10.1029/95JB03048}
}

@article{cycleslip_detect,
  author  = {Liu, Zhizhao},
  title   = {A new automated cycle slip detection and repair method for a single dual-frequency {GPS} receiver},
  journal = {Journal of Geodesy},
  volume  = {85},
  number  = {3},
  pages   = {171--183},
  year    = {2011},
  doi     = {10.1007/s00190-010-0426-y}
}

@article{isam2,
  author  = {Kaess, Michael and Johannsson, Hordur and Roberts, Richard and Ila, Viorela and Leonard, John J. and Dellaert, Frank},
  title   = {{iSAM2}: Incremental smoothing and mapping using the {Bayes} tree},
  journal = {The International Journal of Robotics Research},
  volume  = {31},
  number  = {2},
  pages   = {216--235},
  year    = {2012},
  doi     = {10.1177/0278364911430419}
}

@article{factorgraphs,
  author  = {Dellaert, Frank and Kaess, Michael},
  title   = {Factor Graphs for Robot Perception},
  journal = {Foundations and Trends in Robotics},
  volume  = {6},
  number  = {1-2},
  pages   = {1--139},
  year    = {2017},
  doi     = {10.1561/2300000043}
}

@techreport{gtsam,
  author      = {Dellaert, Frank},
  title       = {Factor graphs and {GTSAM}: A hands-on introduction},
  institution = {Georgia Institute of Technology},
  number      = {GT-RIM-CP\&R-2012-002},
  year        = {2012}
}

@inproceedings{gtsam_gnss,
  title={Open-source factor graph optimization package for {GNSS}: Examples and applications},
  author={Suzuki, Taro},
  booktitle={2025 IEEE/ION Position, Location and Navigation Symposium (PLANS)},
  pages={1394--1402},
  year={2025},
  organization={IEEE},
  doi={10.1109/PLANS61210.2025.11028440}
}

@inproceedings{rtklib,
  author    = {Takasu, Tomoji and Yasuda, Akio},
  title     = {Development of the low-cost {RTK-GPS} receiver with an open source program package {RTKLIB}},
  booktitle = {International Symposium on GPS/GNSS},
  address   = {Jeju, Korea},
  year      = {2009}
}

@Article{rtklibexplorer,
AUTHOR = {Everett, Tim and Taylor, Trey and Lee, Dong-Kyeong and Akos, Dennis M.},
TITLE = {Optimizing the Use of {RTKLIB} for Smartphone-Based {GNSS} Measurements},
JOURNAL = {Sensors},
VOLUME = {22},
YEAR = {2022},
NUMBER = {10},
PAGES = {3825},
DOI = {10.3390/s22103825}
}

@inproceedings{malib,
  author    = {Yamada, Hideki and Matsushita, Saya and
               Yoshida, Keito and Imada, Emi and
               Ozaki, Mei and Nagano, Tatsuya and
               Kogure, Satoshi},
  title     = {{MADOCA-PPP Library (MALIB)} Open-Source
               Software for {PPP} Research Development
               and Demonstration},
  booktitle = {Proceedings of the 39th International
               Technical Meeting of the Satellite
               Division of The Institute of Navigation
               (ION GNSS+ 2026)},
  pages     = {3252--3265},
  year      = {2026},
  doi       = {10.33012/2026.20751}
}

@article{igs_rts,
  author  = {Hadas, Tomasz and Bosy, Jaroslaw},
  title   = {{IGS RTS} precise orbits and clocks verification and quality degradation over time},
  journal = {GPS Solutions},
  volume  = {19},
  number  = {1},
  pages   = {93--105},
  year    = {2015},
  doi     = {10.1007/s10291-014-0369-5}
}

@techreport{galileo_has,
  author      = {{European Union Agency for the Space Programme}},
  title       = {{Galileo High Accuracy Service (HAS)} Service Definition Document},
  institution = {European Union},
  type        = {Issue},
  number      = {1.0},
  year        = {2023},
  doi         = {10.2878/265974},
  url         = {https://www.gsc-europa.eu/sites/default/files/sites/all/files/Galileo-HAS-SDD_v1.0.pdf}
}

@article{galileo_has_fernandez2022,
  author  = {Fernandez-Hernandez, Ignacio and Chamorro-Moreno, Adri{\'a}n and Cancela-Diaz, Sim{\'o}n and Calle-Calle, J. David and Zoccarato, Paolo and Blonski, Daniel and Senni, Tommaso and de Blas, F. Javier and Hern{\'a}ndez, Carmelo and Sim{\'o}n, Javier and Mozo, Alvaro},
  title   = {{Galileo} high accuracy service: Initial definition and performance},
  journal = {GPS Solutions},
  volume  = {26},
  number  = {3},
  pages   = {65},
  year    = {2022},
  doi     = {10.1007/s10291-022-01247-x}
}

@article{beidou_pppb2b,
  author  = {Nie, Zhixi and Xu, Xiaofei and Wang, Zhenjie and Du, Jun},
  title   = {Initial Assessment of {BDS} {PPP-B2b} Service: Precision of Orbit and Clock Corrections, and {PPP} Performance},
  journal = {Remote Sensing},
  volume  = {13},
  number  = {11},
  pages   = {2050},
  year    = {2021},
  doi     = {10.3390/rs13112050}
}

@article{clas,
  author  = {Sato, Kazutoshi and Miya, Masakazu and Fujita, Seigo and Shiono, Hayato and Ota, Koji and Uehara, Akinari},
  title   = {{Quasi-Zenith Satellite System}: The Operation and Evaluation Status of {Japanese} {QZSS Centimeter Level Augmentation Service (CLAS)}},
  journal = {Journal of the Japan Society of Photogrammetry and Remote Sensing},
  volume  = {58},
  number  = {6},
  pages   = {308--312},
  year    = {2019},
  doi     = {10.4287/jsprs.58.308},
  note    = {In Japanese}
}

@article{tpp_li2013,
  author  = {Li, Xingxing and Ge, Maorong and Guo, Bofeng and Wickert, Jens and Schuh, Harald},
  title   = {Temporal point positioning approach for real-time {GNSS} seismology using a single receiver},
  journal = {Geophysical Research Letters},
  volume  = {40},
  number  = {21},
  pages   = {5677--5682},
  year    = {2013},
  doi     = {10.1002/2013GL057818}
}

@article{time_relative_lu2021,
  author  = {Lu, Yangwei and Ji, Shengyue and Tu, Rui and Weng, Duojie and Lu, Xiaochun and Chen, Wu},
  title   = {An Improved Long-Period Precise Time-Relative Positioning Method Based on {RTS} Data},
  journal = {Sensors},
  volume  = {21},
  number  = {1},
  pages   = {53},
  year    = {2021},
  doi     = {10.3390/s21010053}
}

@article{broadcast_discontinuity,
  author  = {Carlin, Luca and Hauschild, Andr{\'e} and Montenbruck, Oliver},
  title   = {Precise point positioning with {GPS} and {Galileo} broadcast ephemerides},
  journal = {GPS Solutions},
  volume  = {25},
  number  = {2},
  pages   = {77},
  year    = {2021},
  doi     = {10.1007/s10291-021-01111-4}
}

@techreport{ps_qzss_005,
  author      = {{Cabinet Office, Government of Japan}},
  title       = {Quasi-Zenith Satellite System Performance Standard ({PS-QZSS-005})},
  institution = {Cabinet Office, Government of Japan},
  year        = {2025},
  month       = aug,
  url         = {https://qzss.go.jp/en/technical/download/pdf/ps-is-qzss/ps-qzss-005.pdf},
  note        = {Section 10.3--10.4}
}

@inproceedings{madoca_ppp_ito2026,
  author    = {Ito, Toshio and Kato, Musashi and Maeda, Hiroaki and Sakai, Yoko and Kishimoto, Motohisa},
  title     = {Development, Operation, and Performance Evaluation of {QZSS MADOCA-PPP} Toward Multi-{GNSS} and Multi-Frequency High-Accuracy Positioning},
  booktitle = {Supplemental Papers: Proceedings of the 39th International Technical Meeting of the Satellite Division of The Institute of Navigation ({ION GNSS+ 2026})},
  year      = {2026},
  address   = {Orlando, Florida, USA},
  doi       = {10.33012/2026.20918}
}

@article{rocken2001,
  author  = {Rocken, Christian and Sokolovskiy, Sergey and Johnson, J. M. and Hunt, D.},
  title   = {Improved Mapping of Tropospheric Delays},
  journal = {Journal of Atmospheric and Oceanic Technology},
  volume  = {18},
  number  = {7},
  pages   = {1205--1213},
  year    = {2001},
  doi     = {10.1175/1520-0426(2001)018<1205:IMOTD>2.0.CO;2}
}

@article{huber1964,
  author  = {Huber, Peter J.},
  title   = {Robust Estimation of a Location Parameter},
  journal = {The Annals of Mathematical Statistics},
  volume  = {35},
  number  = {1},
  pages   = {73--101},
  year    = {1964},
  doi     = {10.1214/aoms/1177703732}
}

@article{hadas2017tropo,
  author  = {Hadas, Tomasz and Teferle, Felix Norman and Kazmierski, Kamil and Hordyniec, Pawel and Bosy, Jaroslaw},
  title   = {Optimum stochastic modeling for {GNSS} tropospheric delay estimation in real-time},
  journal = {GPS Solutions},
  volume  = {21},
  number  = {3},
  pages   = {1069--1081},
  year    = {2017},
  doi     = {10.1007/s10291-016-0595-0}
}

@dataset{uav_gnss_dataset,
  author    = {Niimi, Daiki and Suzuki, Yusuke and Suzuki, Taro},
  title     = {{UAV GNSS} Dataset: Open dataset of raw {GNSS} observations collected during {UAV} flights},
  year      = {2026},
  publisher = {GitHub},
  url       = {https://github.com/DaikiNiimi/uav-gnss-dataset}
}

\end{document}